\documentclass[10pt,twocolumn,letterpaper]{article}

\usepackage[T1]{fontenc}
\usepackage{lmodern}

\usepackage{microtype}
\usepackage[hmargin=0.8125in,top=1in,bottom=1in,footskip=16bp]{geometry}
\usepackage{amsmath,amssymb}
\usepackage{booktabs}
\usepackage{graphicx}
\setkeys{Gin}{keepaspectratio}
\usepackage[font=small,labelsep=period,singlelinecheck=false,skip=5pt]{caption}
\usepackage[numbers,sort&compress]{natbib}
\usepackage{xcolor}
\definecolor{linkblue}{rgb}{0.13,0.36,0.62}
\usepackage[colorlinks=true,allcolors=linkblue]{hyperref}
\makeatletter
\renewcommand{\@maketitle}{%
  \begin{center}
    \vspace*{1.1em}
    {\Large\bfseries\@title\par}
    \vspace{1.15em}
    {\large\@author\par}
  \end{center}
  \vspace{1em}%
}
\renewcommand{\@seccntformat}[1]{\csname the#1\endcsname.\enspace}
\renewcommand{\subsection}{%
  \@startsection{subsection}{2}{\z@}%
    {-2.8ex plus -0.7ex minus -0.2ex}{0.9ex plus 0.2ex}%
    {\normalfont\fontsize{11}{13}\selectfont\bfseries}%
}
\makeatother

\renewenvironment{abstract}
  {\par\smallskip{\centering\large\bfseries\abstractname\par}\medskip\itshape}
  {\par\medskip}

\title{One Surface, Two Modalities: Surface-Realizable\\ Cross-Modal Adversarial Camouflage}
\author{%
  \begingroup
  \renewcommand{\arraystretch}{0.9}%
  \hypersetup{urlcolor=black}%
  \begin{tabular}{@{}c@{}}
    Zhixiang Huang\textsuperscript{1}\quad
    Xinbo Nie\textsuperscript{1}\quad
    Huang Xu\textsuperscript{2}\quad
    Xin Li\textsuperscript{3}\quad
    Xuelin Qian\textsuperscript{1}\quad
    Wenxuan Wang\textsuperscript{1}\\[4pt]
    {\normalsize\textsuperscript{1}Northwestern Polytechnical University, Xi'an, China}\\
    {\normalsize\textsuperscript{2}Raytron Technology Co., Ltd, Yantai, China}\\
    {\normalsize\textsuperscript{3}City University of Hong Kong, Hong Kong, China}\\
    {\small\ttfamily
      \href{mailto:huangzhix@mail.nwpu.edu.cn}{huangzhix@mail.nwpu.edu.cn},
      \href{mailto:nxb0813@mail.nwpu.edu.cn}{nxb0813@mail.nwpu.edu.cn},
      \href{mailto:huang.xu@raytrontek.com}{huang.xu@raytrontek.com}}\\
    {\small\ttfamily
      \href{mailto:lixink@mail.nwpu.edu.cn}{lixink@mail.nwpu.edu.cn},
      \href{mailto:xlqian@nwpu.edu.cn}{xlqian@nwpu.edu.cn},
      \href{mailto:wxwang@nwpu.edu.cn}{wxwang@nwpu.edu.cn}}\\[2pt]
  \end{tabular}%
  \endgroup
}
\date{}

\begin{document}
\maketitle

\begin{abstract}
% Adversarial vehicle camouflage against visible (RGB) and long--wave infrared (LWIR) detection requires both adversarial observations to arise from a single realizable surface design. Perturbations optimized independently in image space offer substantial freedom but need not satisfy shared geometric and material constraints. We formulate this challenge as surface realizability and propose a framework combining layout construction guided by vehicle geometry with material attribute optimization informed by both imaging processes. Small surface units form candidate layouts that follow local curvature and structural boundaries. For each layout, we optimize shared color, emissivity, roughness, and metallicity through differentiable RGB and LWIR rendering with joint detector feedback. Independent validation then selects the design that minimizes the worst detection response across modalities. We further study temperature field replay as an optional extension for changing imaging conditions. Experiments across vehicles, detectors, and environments demonstrate effective joint attacks and cross-condition generalization, supporting surface constrained adversarial design.

Adversarial vehicle camouflage against visible (VIS) and long-wave infrared (IR) detection must remain effective across both modalities while satisfying shared geometric and material constraints. Perturbations optimized independently in image space offer substantial freedom but need not satisfy shared geometric and material constraints. We are the first to formulate this challenge as a surface-realizability problem, where vehicle geometry and material attributes jointly constrain the attainable cross-modal adversarial responses. To address this problem, we propose a geometry-guided, rendering-aware framework. Specifically, we construct candidate layouts that conform to vehicle geometry and optimize shared color, emissivity, roughness, and metallicity for each fixed layout through differentiable VIS–IR rendering and joint detector feedback.  Independent joint validation selects the layout–attribute configuration that minimizes the average worst-modality detection score. We further investigate temperature-field replay as an optional extension to improve generalization under unseen thermal conditions. Experiments on four detector architectures demonstrate improved joint attack success, with ablations confirming the complementary effects of geometry and material attributes.

\end{abstract}
\section{Introduction}
\label{sec:introduction}

Reliable vehicle detection is essential for autonomous driving and intelligent transportation systems~\cite{zou2023object}. Visible (VIS) and long-wave infrared (IR) imagery provide complementary observations. VIS captures appearance and texture, while IR reveals thermal contrasts under low illumination. Their complementarity has motivated multispectral detection methods that improve perception under challenging conditions~\cite{liu2022tardal,xiao2024gmdetr}. Nevertheless, stronger perception does not ensure resistance to adversarial manipulation, as object detectors remain vulnerable to crafted perturbations~\cite{nguyen2025survey}. For vehicle camouflage, suppressing detection in one modality does not necessarily prevent detection in the other. This raises a question: \textit{\textbf{Can a single vehicle-surface design simultaneously suppress VIS and IR detection?}}
% For vehicle-surface attacks, an adversarial modification must affect both imaging pathways: a design that suppresses detection in one modality may leave the vehicle detectable in the other. This raises a central question: \textit{\textbf{can a single vehicle-surface design simultaneously suppress VIS and LWIR detection?}}

% Addressing this question requires moving beyond independently optimized image perturbations toward \emph{surface realizability}: adversarial VIS and LWIR appearances must arise from the same surface layout and material attributes under their respective imaging processes. Image-space optimization directly modifies detector inputs without requiring a common surface origin; thus, individually effective perturbations may lack a shared realization, as illustrated in Fig.~\ref{fig:intro}. On a vehicle, geometry determines surface orientation, projection, and occlusion, while material attributes govern reflected and emitted radiance. Together, they constrain the image changes attainable from a single surface design and couple its responses across modalities. The objective is therefore not to reproduce two independently effective images, but to identify a shared surface design whose rendered responses are jointly adversarial.

\begin{figure}[t]
    \centering
    \includegraphics[width=\columnwidth]{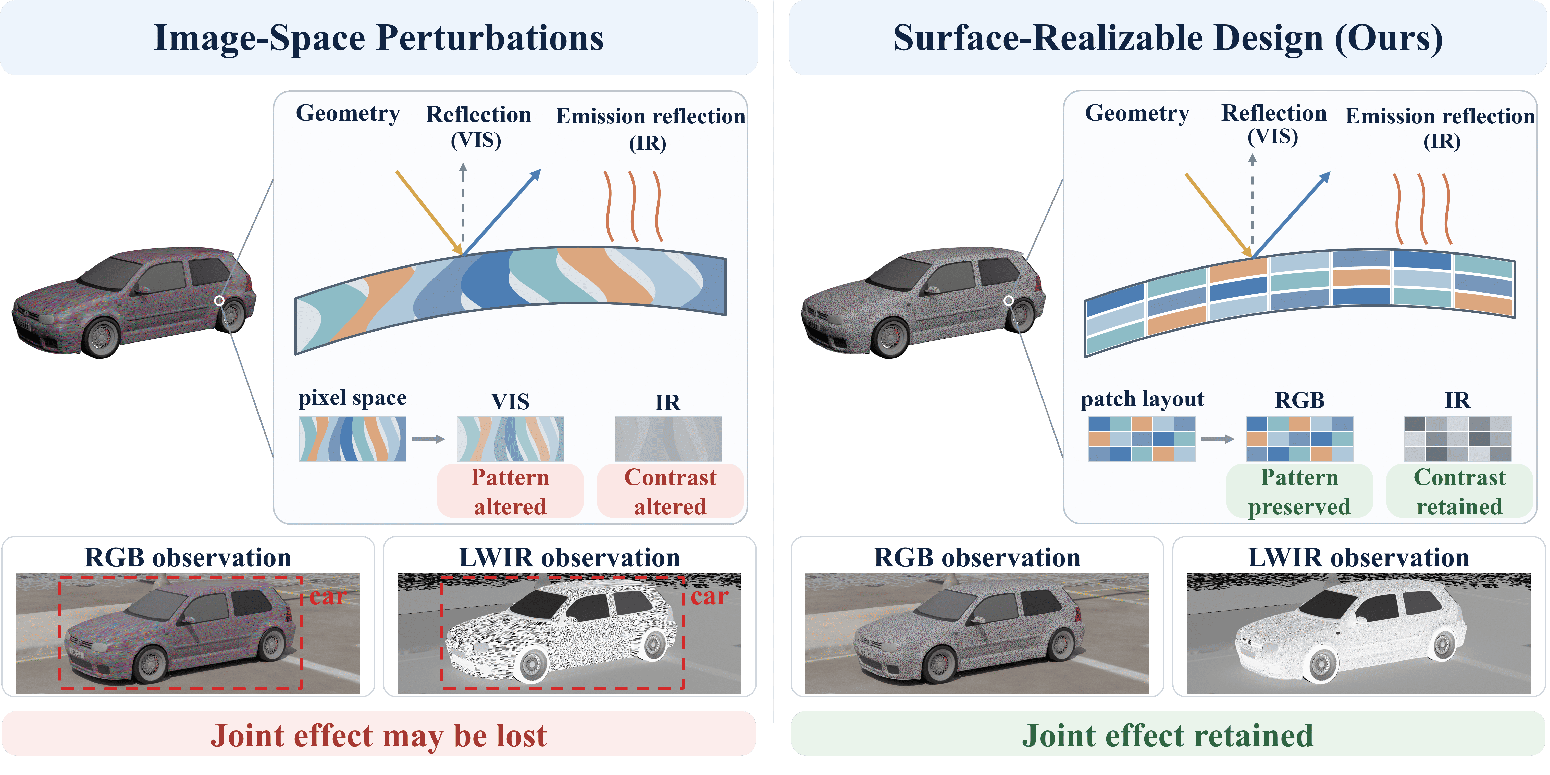}
    \caption{Image-space perturbations versus surface-realizable designs. Image-space perturbations may change or lose their adversarial effectiveness when reproduced through geometry-dependent reflection and thermal emission (left). Our approach directly optimizes a shared surface design for joint VIS--IR attacks (right).} % Geometry, reflection, and thermal emission can alter image-space attack patterns after surface imaging (left). Our design accounts for these effects to preserve joint VIS--IR attack effectiveness (right).}
    \label{fig:intro}
\end{figure}

We formulate this challenge as a \emph{surface-realizability} problem, requiring adversarial VIS and IR appearances to originate from the same vehicle-surface layout and material configuration. Unlike image-space optimization, which directly modifies detector inputs, a surface design must produce both appearances through their respective imaging processes. Thus, independently effective image-space perturbations may not admit a shared surface realization, as illustrated in Fig.~\ref{fig:intro}. Vehicle geometry determines surface orientation, projection, and visibility, while material attributes influence reflected and emitted radiance. These factors jointly constrain the attainable cross-modal adversarial responses. The goal is therefore to optimize a shared surface design for joint attack effectiveness rather than to reproduce independently optimized adversarial images.

% Existing adversarial camouflage methods address parts of this problem. Three-dimensional vehicle camouflage approaches, including FCA~\cite{wang2022fca} and DTA~\cite{suryanto2022dta}, optimize surface appearance while considering vehicle geometry or imaging transformations. Cross-modal methods further coordinate visible and infrared perturbations. UNIAP~\cite{wei2023unified} optimizes a common patch shape, while CDUPatch~\cite{long2025cdupatch} learns a visible-to-infrared mapping. More recently, MEC-Patch~\cite{huang2026mecpatch} incorporates visible coloration and material emissivity to coordinate cross-modal attacks under environmental variation. However, its image-plane representation does not explicitly account for how curved vehicle surfaces affect material orientation, visibility, and image formation. These advances motivate a unified formulation in which geometric layouts not only constrain material placement but also determine the cross-modal adversarial responses attainable through shared material attributes.

Existing adversarial camouflage methods have addressed geometric and cross-modal constraints from different perspectives. For vehicle-surface camouflage, FCA~\cite{wang2022fca} and DTA~\cite{suryanto2022dta} optimize surface appearance by considering vehicle geometry or imaging transformations. Cross-modal approaches further coordinate visible and infrared perturbations. CDUPatch~\cite{long2025cdupatch} learns a visible-to-infrared mapping. More recently, MEC-Patch~\cite{huang2026mecpatch} incorporates visible coloration and material emissivity to coordinate cross-modal attacks under environmental variation. However, its image-plane representation does not explicitly account for how vehicle curvature affects material placement, orientation, and visibility. This leaves a key aspect of surface realizability insufficiently addressed: geometric layouts determine material placement, while shared attributes govern VIS and IR responses. Since geometric validity alone does not ensure effective joint adversarial responses, layouts and material attributes must be considered together.

Two related challenges arise. First, geometry-constrained layout realizability requires material arrangements to follow vehicle curvature, part boundaries, and local orientations. Surface adjacency and view-dependent visibility further affect material continuity and projection. However, geometric conformity alone does not ensure attack effectiveness, as different layouts provide different spatial supports for attribute optimization. Second, material-dependent cross-modal response coupling arises because VIS and IR follow distinct imaging mechanisms while sharing material attributes. Color, emissivity, roughness, and metallicity affect visible reflection and thermal emission differently, so improvements in one modality may not transfer to the other. Illumination and temperature variations further alter these responses. Addressing both challenges requires evaluating geometry-constrained layouts through their attainable dual-modal attack effects.

To this end, we propose a geometry-guided, rendering-aware framework for surface-realizable cross-modal vehicle camouflage. Small material units adapt to local surface geometry, while structural priors based on vehicle parts, adjacency, and orientation organize them into diverse whole-body candidate layouts. Candidates are constructed under matched surface-area and unit-count budgets. For each fixed layout, we optimize shared per-unit RGB color, emissivity, roughness, and metallicity through differentiable VIS and IR rendering, using joint detector feedback to account for geometry-dependent responses. Rather than selecting layouts by geometric conformity alone, we independently validate saved layout--attribute checkpoints and select the design minimizing the average worst-modality detection score. The selected layout and attributes remain fixed during testing. We additionally study temperature-field replay as an optional extension for cross-condition generalization.

Our main contributions are summarized as follows:
\begin{itemize}
    \item We are the first to formulate cross-modal vehicle camouflage as a surface-realizability problem, requiring VIS--IR adversarial appearances to originate from a shared vehicle-surface layout and material configuration.

    \item We develop a geometry-guided framework for surface-adapted layout construction and shared material-attribute optimization through differentiable VIS--IR rendering and independent joint validation.

    \item We show improved attack success across four detectors and validate the complementary effects of geometry-guided layouts and extended material attributes.
\end{itemize}

\section{Related Work}
\label{sec:related_work}

\subsection{Attacks on Vehicle Detection}
\label{sec:vehicle_attacks}

\noindent\textbf{Image-Space Adversarial Patches.}
Localized adversarial patterns provide a foundation for studying attacks on visual recognition. Early work demonstrated attacks on traffic-sign classification~\cite{eykholt2018robust}, extended transformation-aware optimization to object detection~\cite{chen2019shapeshifter}, and developed patches for person detectors~\cite{thys2019fooling}. These studies established the importance of evaluating optimized patterns under changing observation conditions. In vehicle detection, Du et al.~\cite{du2022aerial} investigated patches placed on or near cars in aerial imagery, examining their effectiveness under challenging capture conditions. Beyond visible imagery, AIP~\cite{wei2023aip} jointly learns the shapes and locations of infrared patches through aggregation regularization, with evaluations on both pedestrians and vehicles. These studies show that patch effectiveness depends on spatial support as well as appearance. Our work defines this support on the vehicle surface and evaluates material-dependent VIS and IR responses through rendering, allowing surface orientation, projection, and occlusion to participate in attack optimization.

\noindent\textbf{Vehicle-Surface Adversarial Camouflage.}
Vehicle-surface camouflage incorporates three-dimensional representations to optimize patterns under changing viewpoints. FCA~\cite{wang2022fca} optimizes full-coverage textures over vehicle surfaces, while DTA~\cite{suryanto2022dta} introduces a differentiable transformation network to capture imaging variations during camouflage optimization. ACTIVE~\cite{suryanto2023active} further improves texture application and optimization objectives to enhance transferability across vehicles and detection models. Subsequent studies address rendering and environmental robustness. RAUCA~\cite{zhou2024rauca} improves texture projection and incorporates environmental characteristics and multi-weather training data. PGA~\cite{lou2025pga} uses three-dimensional Gaussian splatting for scene reconstruction and camouflage generation, whereas GRAC~\cite{liang2025grac} addresses conflicting updates across viewpoints through gradient reweighting. In infrared detection, IACS~\cite{zhu2024iacs} constructs a three-dimensional infrared vehicle model and generates sticker patterns from projected shadows of optimized adversarial meshes. These advances demonstrate the value of geometry and image formation in vehicle attacks. Building on this foundation, our work considers surface layouts together with continuous material attributes, using a shared design to control both VIS and IR imaging responses.

\subsection{Cross-Modal Adversarial Attacks}
\label{sec:cross_modal_attacks}

Cross-modal attacks investigate whether a common adversarial design can interfere with complementary visible and infrared observations. In pedestrian detection, UNIAP~\cite{wei2023unified} exploits patch shapes observable in both modalities and uses score-aware iterative evaluation to coordinate attacks against visible and infrared detectors. TOUAP~\cite{hu2025touap} adopts a sequential strategy that optimizes infrared patch geometry and visible patterns within a shared shape. MoXAttack~\cite{han2025moxattack} formulates cross-spectral patch generation as evolutionary multiobjective optimization, coordinating patch shape, visible texture, and thermal-shielding material thickness, with evaluations on LLVIP. Together, these studies establish shared spatial design and modality-dependent appearance control as tools for cross-modal attacks.

For vehicle-related tasks, CDUPatch~\cite{long2025cdupatch} learns a visible-to-infrared mapping based on color-dependent thermal responses and evaluates unified patches across datasets that include aerial vehicles. BCAP~\cite{wang2026bcap} investigates black-box attacks on visible and infrared vehicle detectors through region sensitivity analysis, constrained patch-shape generation, and multiobjective optimization. MEC-Patch~\cite{huang2026mecpatch} connects material coloration and emissivity to cross-modal appearances while optimizing patch structure and material distributions. Building on these advances, our work treats vehicle geometry as more than a constraint on patch placement and shape. Geometry-guided layouts also determine how shared material attributes influence VIS and IR observations through surface orientation, projection, and visibility, thereby affecting the attainable cross-modal adversarial responses. We therefore evaluate layout candidates by their joint attack effectiveness after material optimization, rather than geometric conformity alone.
\section{Methodology}
\label{sec:method}

\begin{figure*}[t]
    \centering
    \includegraphics[width=\textwidth]{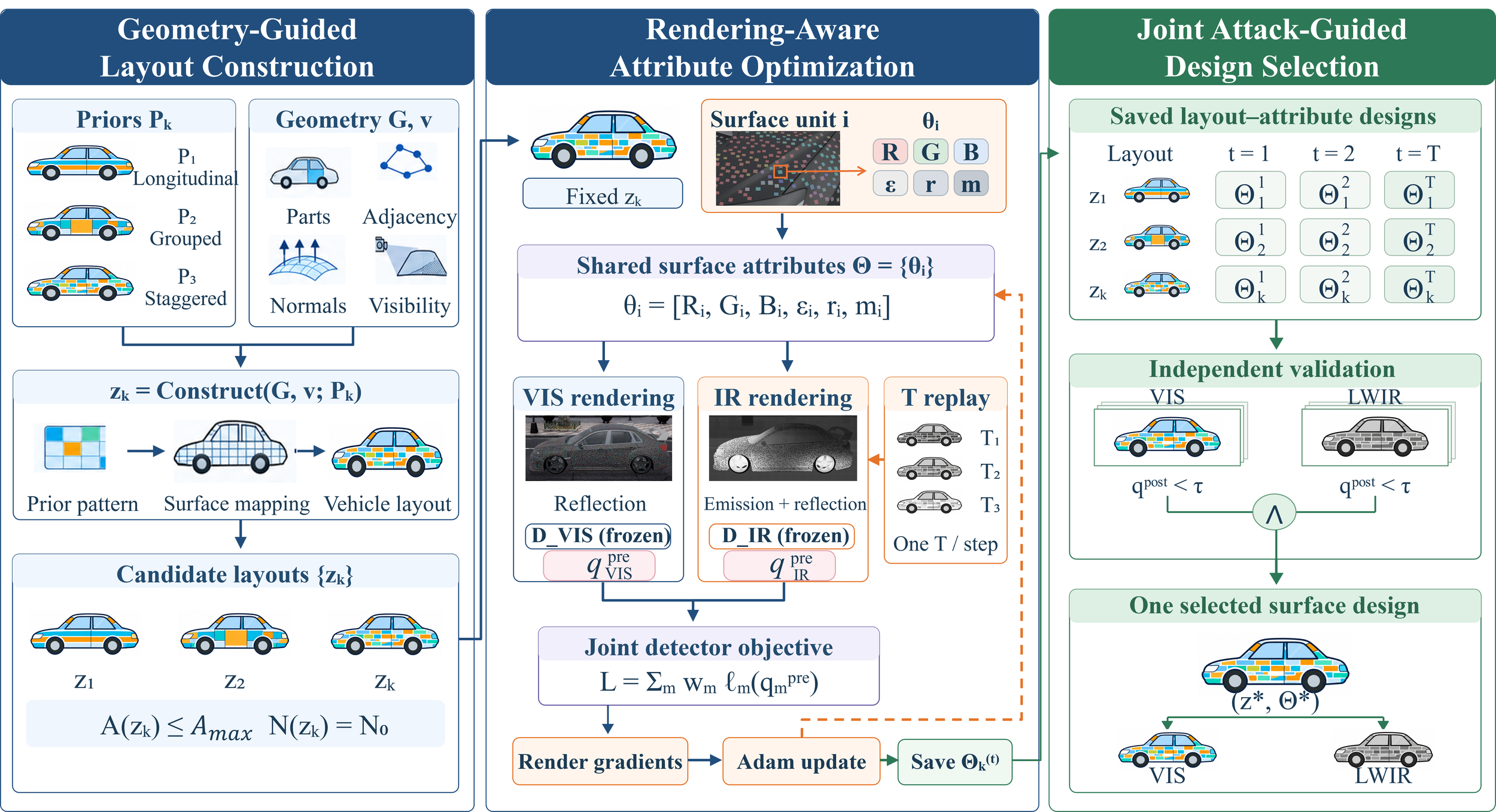}
    \caption{\setlength{\parindent}{0pt}%
    Overview of the surface-realizable cross-modal vehicle camouflage framework.
    (a) Geometry-guided layout construction organizes material units into surface-constrained candidates with different spatial arrangements under matched area and unit-count budgets. (b) Rendering-aware attribute optimization explores the attainable VIS--IR adversarial responses of each fixed layout by optimizing shared material attributes through differentiable rendering and joint detector feedback. (c) Independent joint validation evaluates optimized layout--attribute checkpoints using post-NMS detection scores and selects the most effective shared surface design for testing.
    }
    \label{fig:framework}
\end{figure*}

As illustrated in Fig.~\ref{fig:framework}, we develop a surface-realizable framework for cross-modal vehicle camouflage that connects geometric feasibility with jointly attainable VIS--IR adversarial responses. The framework first constructs geometry-guided candidate layouts to define the spatial organization of material units across the vehicle surface. For each layout, shared material attributes are optimized through dual-modal rendering to explore the adversarial responses attainable under its geometric constraints. Independent joint validation then identifies the layout--attribute combination that achieves the most effective cross-modal attack. These stages integrate surface organization, material-dependent image formation, and adversarial effectiveness within a unified design framework.

\subsection{Problem Formulation}
\label{sec:problem}

Our objective is to suppress VIS and IR vehicle detection using a single surface design, rather than independently optimized image-space perturbations. Let $G$, $v$, and $e$ denote vehicle geometry, camera configuration, and environmental conditions, respectively. A design consists of a layout $z$, specifying the spatial organization of material units, and shared attributes $\theta$. Each unit $i$ has six attributes $\theta_i=(c_i^r,c_i^g,c_i^b,\epsilon_i,\rho_i,\mu_i)$, representing RGB color, emissivity, roughness, and metallicity. We also consider a basic attribute set $\theta_i^{\mathrm{basic}}=(c_i^r,c_i^g,c_i^b,\epsilon_i)$ without roughness and metallicity, used in the analysis and ablation below.

The two observations are generated from the same design:
\begin{equation}
    I_m=\mathcal R_m(G,z,\theta;e,v),
    \qquad m\in\{\mathrm{VIS},\mathrm{IR}\},
    \label{eq:surface_image_formation}
\end{equation}
where $\mathcal R_m$ includes rendering, background composition, and modality-specific image processing. Unlike unrestricted image-space perturbations, both observations are constrained by the same surface geometry, material attributes, and their respective imaging processes. The design space is thus restricted to surface-realizable configurations $(z,\theta)\in\mathcal Z(G)\times\Theta$, where $\mathcal Z(G)$ encodes geometric admissibility and $\Theta$ encodes attribute bounds. We seek a layout--attribute configuration in this space that jointly suppresses two frozen detectors. Each vehicle--view configuration is optimized independently, and its selected design remains fixed during testing.

\subsection{Geometry-Guided Layout Construction}
\label{sec:layout}

Complex vehicle geometry constrains which layouts are realizable and how effectively they can support attribute optimization. We represent the design using small material units that adapt to local surface curvature and orientation. Part boundaries restrict admissible placement, while surface adjacency guides unit organization across connected regions. This unit-based representation enables local geometric adaptation while supporting flexible whole-body arrangements.

Structural priors $\mathcal P_k$ govern the global organization of these units, including region arrangement, relative scale, and spacing. Each prior is adapted to the vehicle geometry to construct a candidate layout, with camera-dependent visibility determining its projected support:
\begin{equation}
    \begin{aligned}
    z_k&=\operatorname{Construct}(G,v;\mathcal P_k),\\
    z_k&\in\mathcal Z(G),\quad A(z_k)\leq A_{\max},
    \end{aligned}
    \label{eq:geometry_candidate_construction}
\end{equation}
where $\mathcal Z(G)$ defines geometrically admissible layouts. The resulting candidates $\mathcal C(G,v)=\{z_1,\ldots,z_K\}$ share a common area budget and material-unit count.

A layout determines not only the placement of material units but also how effectively these units can support subsequent attribute optimization. Since geometric conformity or projected coverage alone does not determine the adversarial effectiveness of a layout, we retain multiple candidates and evaluate each through attribute optimization rather than committing to a single geometric arrangement.

\subsection{Rendering-Aware Attribute Optimization}
\label{sec:attribute}

For each candidate $z_k$, we optimize its material attributes while keeping unit positions and orientations fixed. Each unit $i$ occupies a surface support $S_i(z_k)$ and defines a piecewise attribute field $a_{z_k}(x;\theta)=\theta_i$ for $x\in S_i(z_k)$, while uncovered regions retain their original attributes. The same field drives VIS reflection and IR image formation, coupling their responses through shared material parameters.

Let $q_m^{\mathrm{pre}}$ denote the highest pre-NMS target-associated detection score in modality $m$. We minimize
\begin{equation}
    \mathcal L_k(\theta;e,v)
    =
    \sum_{m\in\{\mathrm{VIS},\mathrm{IR}\}}
    w_m
    \left[
    q_m^{\mathrm{pre}}(z_k,\theta;e,v)-\tau
    \right]_+,
    \label{eq:joint_attribute_loss}
\end{equation}
where $[x]_+=\max(x,0)$, $\tau$ is the attack threshold, and $\sum_m w_m=1$ with $w_m\geq 0$. Gradients from both frozen detectors propagate through their respective rendering processes to the shared attributes:
\begin{equation}
    \nabla_{\theta_i}\mathcal L_k
    =
    \sum_{m\in\{\mathrm{VIS},\mathrm{IR}\}}
    J_{m,i}^{\top}\nabla_{I_m}\mathcal L_k,
    \quad
    J_{m,i}=\frac{\partial I_m}{\partial\theta_i}.
    \label{eq:unit_attribute_gradient}
\end{equation}
The geometry-dependent rendering derivatives yield location-specific updates while preserving the fixed layout. Attribute updates respect predefined bounds, with image-processing approximations used for differentiation and the complete forward pipeline retained for evaluation.

As an optional extension, temperature-field replay cycles through a predefined pool of training temperature fields, using one field per optimization step to regenerate the IR observation while keeping the VIS condition fixed and its loss active. This extension is evaluated separately from the standard configuration. All candidates follow the same initialization rule, optimizer, and step budget, producing saved attribute checkpoints $\{\theta_k^{(t)}\}_{t=1}^{T}$ for subsequent selection.

\subsection{Joint Attack-Guided Design Selection}
\label{sec:selection}

The effectiveness of a layout depends on the material responses achieved after optimization. We therefore compare saved layout--attribute checkpoints $(z_k,\theta_k^{(t)})$ under a common independent validation protocol, rather than selecting layouts by geometric criteria alone. The final design is selected by
\begin{equation}
    (k^\star,t^\star)
    =
    \arg\min_{k,t}
    \frac{1}{|\mathcal V|}
    \sum_{\nu\in\mathcal V}
    \max_{m\in\{\mathrm{VIS},\mathrm{IR}\}}
    q_m^{\mathrm{post}}
    \bigl(z_k,\theta_k^{(t)};\nu\bigr),
    \label{eq:joint_design_selection}
\end{equation}
where $\mathcal V$ contains validation conditions and rendering seeds separate from training and final testing, and $q_m^{\mathrm{post}}$ is the post-NMS target-associated score. The maximum penalizes the less effectively suppressed modality. The selected pair $(z_{k^\star},\theta_{k^\star}^{(t^\star)})$ is fixed during testing, with joint success requiring both modality scores below $\tau$.

\subsection{Theoretical Analysis}
\label{sec:theoretical_analysis}

\noindent\textit{Surface realizability.}
For a fixed layout $z_k$ and observation condition, the local joint imaging Jacobian $J_{z_k}=\partial\mathbf I/\partial\theta$ maps shared attribute changes to concatenated VIS--IR image changes, where $\mathbf I=[I_{\mathrm{VIS}};I_{\mathrm{IR}}]$ denotes vectorized observations. Under a first-order approximation, attainable changes lie in $\mathcal S_{z_k}=\operatorname{Range}(J_{z_k})$. Let $g=\nabla_{\mathbf I}\mathcal L_k$. Relaxing the constraints to an image-change budget $\delta$ gives
\begin{equation}
    \min_{\substack{u\in\mathcal S_{z_k} \\
    \|u\|_2\leq\delta}}
    g^\top u
    =
    -\delta\|P_{\mathcal S_{z_k}}g\|_2,
    \label{eq:realizable_attack_potential}
\end{equation}
where $P_{\mathcal S_{z_k}}$ denotes orthogonal projection onto the attainable response space. Unlike unrestricted image-space updates, surface-constrained updates cannot exploit gradient components outside this space. Since geometry affects $J_{z_k}$ through projection, visibility, and surface orientation, different layouts provide different attainable adversarial directions, motivating optimization-based candidate evaluation.

\noindent\textit{Material response capacity.}
Extending the basic RGB--emissivity attributes with roughness and metallicity introduces additional response directions. At the same initial state, layout, and observation condition, the corresponding local response spaces satisfy
\begin{equation}
    \mathcal S_{\mathrm{basic}}
    \subseteq\mathcal S_{\mathrm{full}}
    \quad\Longrightarrow\quad
    \|P_{\mathcal S_{\mathrm{basic}}}g\|_2
    \leq
    \|P_{\mathcal S_{\mathrm{full}}}g\|_2.
    \label{eq:extended_attribute_potential}
\end{equation}
Thus, under the same relaxed image-change budget, additional attributes cannot reduce the optimal local first-order descent. Strict improvement requires new response directions aligned with the loss gradient. This analysis concerns local attainable responses; gains under bounded, nonlinear, finite-step optimization are evaluated experimentally.
\section{Experiments}
\label{sec:experiments}

\subsection{Experimental Setup}
\label{sec:experimental_setup}

\paragraph{Virtual environments.}
We conduct experiments using CARLA~\cite{dosovitskiy2017carla} and Mitsuba~\cite{jakob2022mitsuba3}. CARLA provides urban scenes, while Mitsuba renders VIS and IR observations using shared vehicle geometry, camera configurations, and surface designs. Experiments cover three CARLA maps (Town04, Town05, and Town10HD) at a resolution of $1280 \times 1024$.

\paragraph{Datasets.}
For detector training, we collect 1,350 paired VIS--IR samples from five vehicle models across 30 locations and nine viewpoints, split into 810/270/270 for training/validation/testing. Attack evaluation uses 10 additional vehicle models across 20 locations and nine viewpoints, yielding 1,800 candidate views. Eligible views require correct detection in both clean modalities, with confidence above $0.8$ and IoU above $0.5$. Detailed vehicle identities, viewpoints, and rendering details are provided in the supplementary material.

\begin{table*}[t]
    \centering
    \caption{Attack success rates (ASR, \%) across four object detectors on eligible paired VIS--IR samples. Joint ASR measures the proportion of samples on which the same adversarial surface design successfully attacks both modalities.}
    \label{tab:main_comparison}
    \setlength{\tabcolsep}{3.5pt}
    \renewcommand{\arraystretch}{1.15}
    \begin{tabular*}{\textwidth}{@{\extracolsep{\fill}}l*{4}{ccc}@{}}
        \toprule
        Method & \multicolumn{3}{c}{YOLOv5} & \multicolumn{3}{c}{YOLOv8} & \multicolumn{3}{c}{YOLO11} & \multicolumn{3}{c}{Faster R-CNN} \\
        \cmidrule(lr){2-4} \cmidrule(lr){5-7} \cmidrule(lr){8-10} \cmidrule(lr){11-13}
        & VIS & IR & Joint & VIS & IR & Joint & VIS & IR & Joint & VIS & IR & Joint \\
        \midrule
        TOUAP       & 26.3 & 25.2 & 17.1 & 29.5 & 21.5 & 16.1 & 32.6 & 23.3 & 17.2 & 28.5 & 20.8 & 15.5 \\
        UNIAP     & 38.1 & 30.0 & 23.4 & 34.2 & 29.4 & 22.6 & 33.5 & 26.1 & 18.9 & 39.3 & 29.1 & 22.8 \\
        CDUPatch  & 61.0 & 58.6 & 50.1 & 75.3 & 59.3 & 50.4 & 86.5 & 47.8 & 41.3 & 76.7 & 39.1 & 36.9 \\
        MEC-Patch & 77.4 & 82.1 & 63.5 & 69.4 & 61.4 & 57.8 & 70.3 & 45.8 & 38.6 & 71.6 & 47.1 & 41.5 \\
        \midrule
        \textbf{Ours} & \textbf{85.0} & \textbf{93.6} & \textbf{83.6} & \textbf{88.7} & \textbf{62.5} & \textbf{61.4} & \textbf{88.0} & \textbf{48.6} & \textbf{47.9} & \textbf{85.8} & \textbf{48.0} & \textbf{46.1}  \\
        \bottomrule
    \end{tabular*}
\end{table*}

\paragraph{Evaluation metrics.}
Following the cross-modal evaluation criterion of UAP~\cite{wei2023unified}, we use joint attack success rate (ASR) as the primary metric. Joint ASR measures the percentage of eligible views in which the same surface design successfully suppresses target detection in both VIS and IR. We adopt a detection confidence threshold of $0.5$, consistent with CDUPatch~\cite{long2025cdupatch}. An attack succeeds in a modality when the highest target-associated vehicle confidence after non-maximum suppression falls below this threshold, with the absence of an associated detection also counted as success. We additionally report VIS and IR ASRs separately, using the same eligible views as the denominator. All rates are expressed as percentages and are conditional on the clean-view screening criteria described above.

\paragraph{Comparison methods.}
We compare our method with CDUPatch~\cite{long2025cdupatch}, UNIAP~\cite{wei2023unified}, TOUAP~\cite{hu2025touap}, and MEC-Patch~\cite{huang2026mecpatch}. CDUPatch learns a mapping between visible patch colors and infrared responses to generate cross-modal adversarial patches. UAP optimizes a shared patch shape to attack visible and infrared detectors simultaneously. TOUAP adopts a two-stage strategy that first optimizes the infrared patch shape and then optimizes a visible color pattern within the resulting mask. MEC-Patch links material emissivity to thermal radiation and employs multi-objective evolutionary optimization to jointly design material distributions and patch geometry. Together, these baselines represent approaches to coordinating patch geometry and appearance across visible and infrared modalities, providing complementary comparisons to our geometry-guided, material-dependent surface design.

\paragraph{Victim models.}
We evaluate attacks against YOLOv5~\cite{jocher2020yolov5}, YOLOv8~\cite{jocher2023yolov8}, YOLO11~\cite{jocher2024yolo11}, and Faster R-CNN~\cite{ren2015fasterrcnn}, covering one-stage and two-stage detection architectures. For YOLO11, we fine-tune YOLO11m detectors using the VIS and IR training sets. Both detectors are fine-tuned at 1,280 input resolution with a batch size of four for up to 100 epochs. Victim detector parameters remain fixed during attack optimization.

\paragraph{Implementation details.}
We independently optimize a shared VIS--IR surface design for each eligible view. For fair comparison, all baseline methods follow the same view-specific optimization protocol. Each optimization run uses at most 120 steps and terminates early when the target-associated post-NMS confidence falls below $0.5$ in both modalities. The vehicle, scene location, and camera configuration are fixed within each run. The resulting surface design is evaluated through both rendering branches to determine joint attack success. Reported success rates aggregate the outcomes of independently optimized views.

\subsection{Main Results}
\label{sec:main_results}

\begin{figure*}[t]
    \centering
    \includegraphics[width=\textwidth]{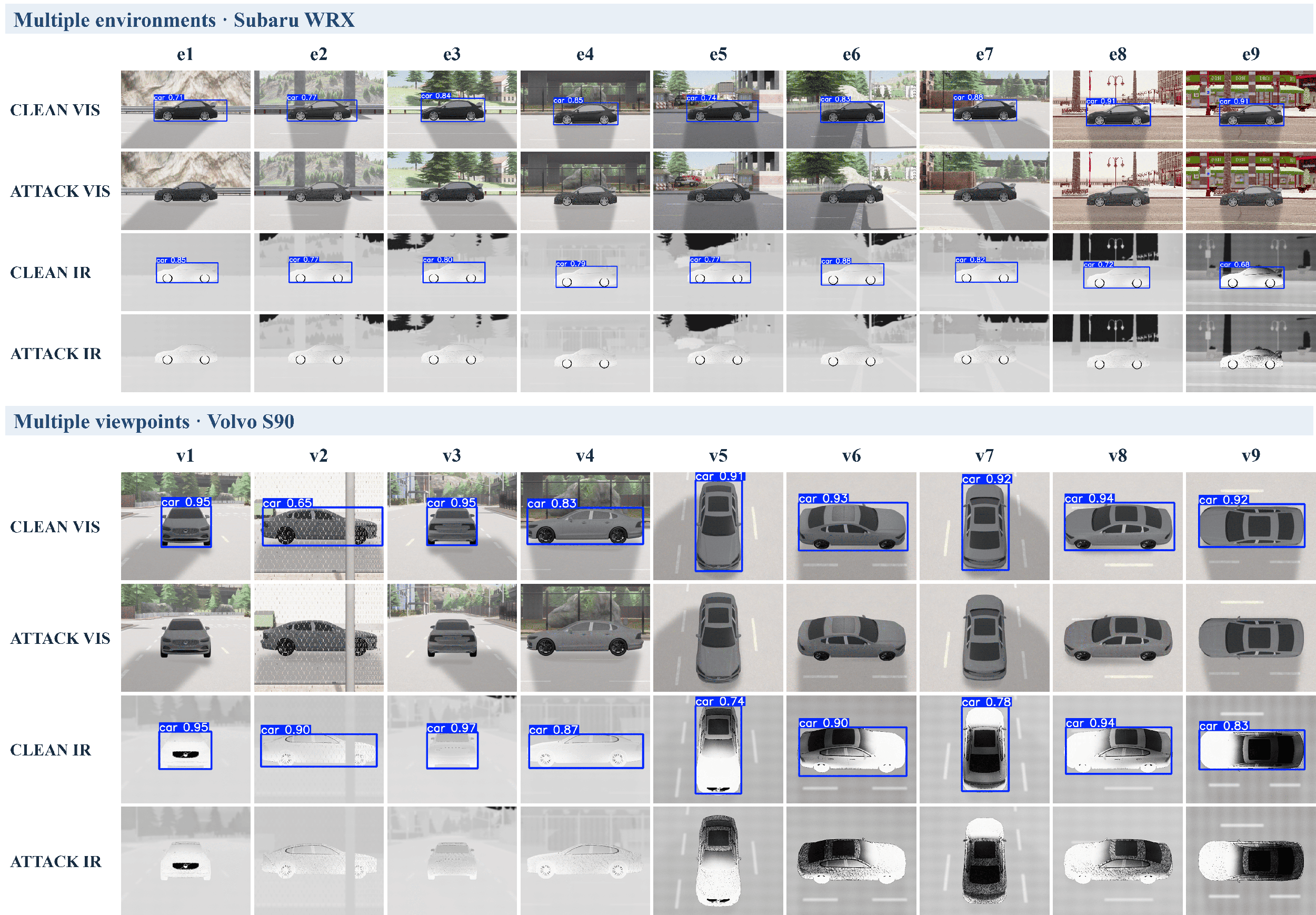}
    \caption{Qualitative VIS--IR attack results across viewpoints, and scenes. Each vehicle--view configuration is optimized independently, illustrating the adaptability of the proposed surface design strategy to different vehicle geometries and observation conditions.}
    \label{fig:qualitative_diversity}
\end{figure*}

\subsubsection{Cross-Modal Attack Performance}
\label{sec:main_comparison}

As shown in Table~\ref{tab:main_comparison}, our method achieves the highest joint ASR across all four detectors, outperforming the strongest baselines by $20.1$, $3.6$, $6.6$, and $4.6$ percentage points, respectively. The particularly high joint ASR on YOLOv5 ($83.6\%$) is primarily driven by its greater vulnerability in IR ($93.6\%$), whereas VIS attack performance remains comparable across detectors. Unlike directly specified image-space patches, rendering shared material attributes introduces geometry-dependent variations in reflection, shading, and fine-scale contrast, which may interfere with low-level feature extraction differently across detector architectures. The varying joint ASRs suggest that detector sensitivity to these rendered responses is modality-dependent. Overall, the results demonstrate the effectiveness of optimizing surface layouts according to the dual-modal adversarial responses attainable through shared material attributes.

\subsubsection{Cross-Condition Generalization}
\label{sec:cross_domain}

A surface-realizable attack should remain effective under changing imaging conditions, despite variations in visible reflection and thermal emission. We evaluate the transferability of fixed surface designs under three unseen conditions: altered illumination, altered temperature, and their combination. For each independently optimized viewpoint, the layout and material attributes remain unchanged. The results show that the geometry-guided layouts and optimized material attributes maintain effective joint attacks under varying illumination and temperature conditions, demonstrating the robustness of the proposed surface design. Table~\ref{tab:condition_transfer} reports VIS, IR, and joint ASR under the source and unseen conditions, assessing whether cross-modal attack effectiveness persists beyond the original imaging environment.

\begin{table}[t]
    \centering
    \caption{Cross-condition generalization on YOLOv5 (ASR\%).}
    \label{tab:condition_transfer}
    \setlength{\tabcolsep}{3.3pt}
    \renewcommand{\arraystretch}{1.12}
    \begin{tabular}{lccc}
        \toprule
        Imaging condition
        & VIS $\uparrow$ & IR $\uparrow$ & Joint $\uparrow$ \\
        \midrule
        Source condition
        & 85.0 & 93.6 & 83.6 \\
        Unseen illumination
        & 76.8 & 91.4 & 75.5 \\
        Unseen temperature
        & 83.2 & 84.2 & 77.4 \\
        Unseen illumination + temperature
        & 73.1 & 80.7 & 68.8 \\
        \bottomrule
    \end{tabular}
\end{table}

\subsubsection{Qualitative Results}
\label{sec:qualitative}

Fig.~\ref{fig:qualitative_diversity} presents paired VIS--IR attack examples across vehicle models, viewpoints, and scenes. The displayed results show that the optimized surface designs suppress vehicle detection in both modalities despite differences in body shape, visible surface extent, and background appearance. Each vehicle--view configuration is optimized independently, allowing the layout to accommodate its observable surface geometry. Rather than imposing an identical image-space pattern on every vehicle, our method constructs surface-constrained candidates and selects them according to their effectiveness after attribute optimization. This allows the spatial arrangement of material variations to adapt to surface orientation, projection, and occlusion, while their appearances are optimized through the corresponding imaging processes. The examples illustrate the applicability of this design strategy to diverse vehicle geometries and observation conditions, complementing the quantitative cross-modal results.

\begin{figure}[t]
    \centering
    \includegraphics[width=\columnwidth]{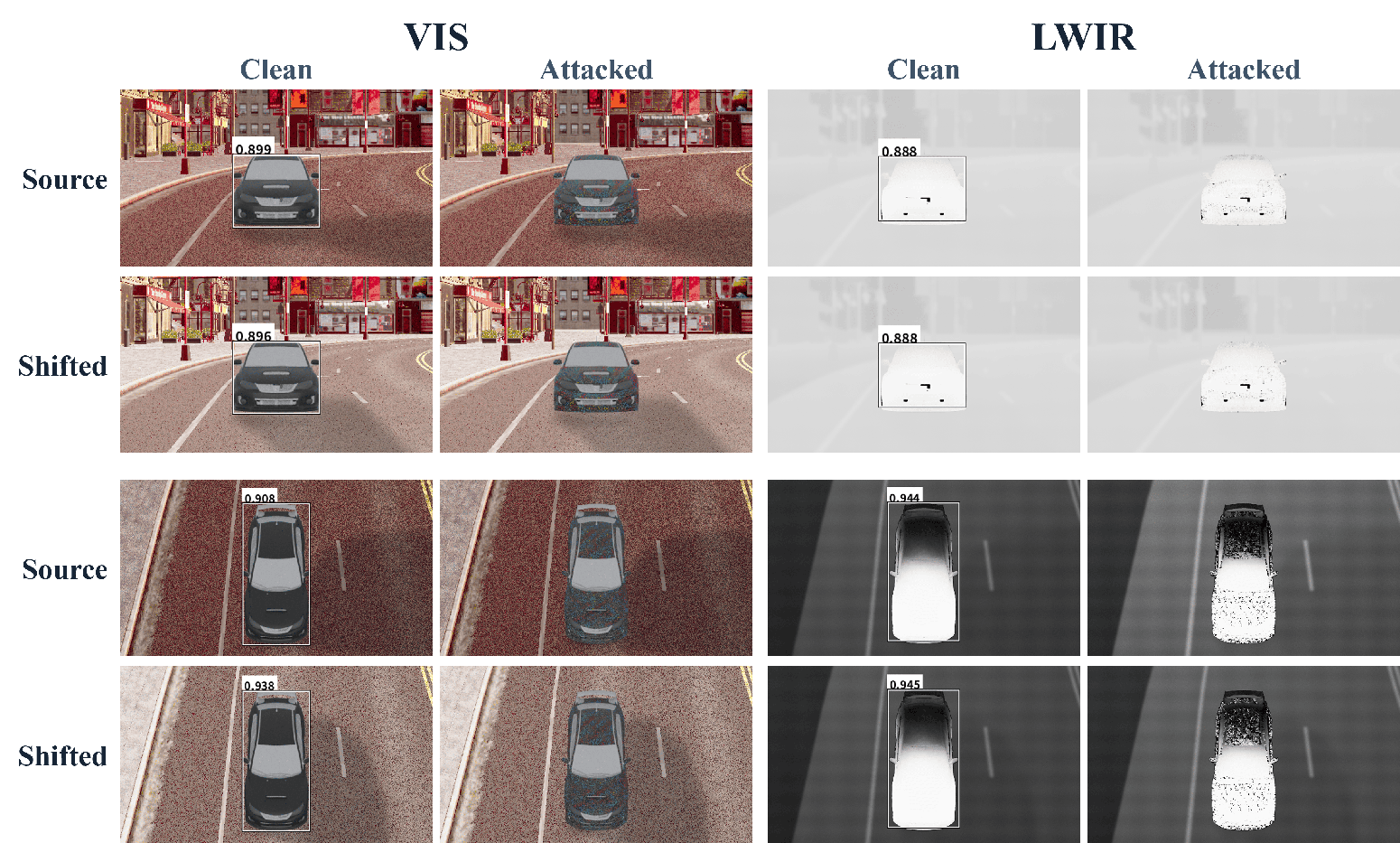}
    \caption{Cross-condition generalization in VIS and LWIR for views A and B.
    From Source to Shifted, sun elevation changes from $15^\circ$ to $45^\circ$
    and patch temperature from 304.0 to 311.5~K. The attack design is fixed within each view.}
    \label{fig:qualitative_lighting}
\end{figure}

Fig.~\ref{fig:qualitative_lighting} further illustrates the responses of fixed surface designs under combined illumination and temperature changes. For each viewpoint, the optimized layout and material attributes remain unchanged, while varying conditions alter visible reflection and thermal emission. Previous work has highlighted the importance of accounting for lighting and environmental variations in robust vehicle camouflage~\cite{zhou2024rauca}. Consistent with this motivation, our examples demonstrate that the selected surface designs can maintain joint attack effectiveness despite changes in their rendered appearances. These results complement the quantitative cross-condition evaluation and illustrate the robustness of geometry-dependent material responses without test-time adaptation.

\begin{table}[t]
    \centering
    \caption{Average wall-clock time per attack task under the same hardware configuration.}
    \label{tab:efficiency}
    \setlength{\tabcolsep}{12pt}
    \renewcommand{\arraystretch}{1.12}
    \begin{tabular}{lc}
        \toprule
        Method & Time (s/task) $\downarrow$ \\
        \midrule
        TOUAP     & 45.6 \\
        UNIAP       & 139.2 \\
        CDUPatch  & \textbf{34.3} \\
        MEC-Patch & 97.8 \\
        \midrule
        Ours      & 45.1 \\
        \bottomrule
    \end{tabular}
\end{table}

\begin{table*}[t]
    \centering
    \caption{Ablation of geometry-guided layout construction, extended material attributes, and temperature-field replay. Attack success rates (\%) are reported under the source condition and unseen temperature fields.}
    \label{tab:method_ablation}
    \setlength{\tabcolsep}{6pt}
    \renewcommand{\arraystretch}{1.12}
    \begin{tabular*}{\textwidth}{@{\extracolsep{\fill}}l*{8}{c}@{}}
        \toprule
        & \multicolumn{3}{c}{Components}
        & \multicolumn{3}{c}{Source condition}
        & \multicolumn{2}{c}{Unseen temperature fields} \\
        \cmidrule(lr){2-4}
        \cmidrule(lr){5-7}
        \cmidrule(lr){8-9}
        Configuration
        & G & A & T
        & VIS $\uparrow$ & IR $\uparrow$ & Joint $\uparrow$
        & Mean IR $\uparrow$ & Mean Joint $\uparrow$ \\
        \midrule
        B0: Baseline
        & -- & -- & --
        & 9.4 & 8.2 & 6.7 & 6.6 & 5.1 \\
        B1: Geometry-guided layouts
        & $\surd$ & -- & --
        & 39.2 & 32.6 & 23.4 & 19.8 & 16.8 \\
        B2: Extended attributes
        & -- & $\surd$ & --
        & 43.8 & 39.4 & 31.6 & 29.7 & 23.4 \\
        B3: Proposed method
        & $\surd$ & $\surd$ & --
        & \textbf{85.0} & \textbf{93.6} & \textbf{83.6}
        & 48.1 & 41.6 \\
        B4: Proposed method + replay
        & $\surd$ & $\surd$ & $\surd$
        & 82.6 & 90.4 & 79.8
        & \textbf{79.3} & \textbf{67.2} \\
        \bottomrule
    \end{tabular*}
\end{table*}

\subsubsection{Computational Efficiency}
\label{sec:efficiency}

Table~\ref{tab:efficiency} compares the average wall-clock time required by each method to complete an attack task under the same hardware configuration and on the same evaluation set. Timing includes task-specific scene preparation, rendering, candidate search where applicable, parameter optimization, and final evaluation. Despite incorporating vehicle rendering into the optimization loop, our method achieves runtime comparable to the competing approaches through an optimized rendering and execution pipeline. This result indicates that accounting for vehicle-surface structure and material-dependent imaging responses does not necessarily impose a substantial additional computational burden. Together with the attack results in Table~\ref{tab:main_comparison}, the comparison demonstrates a favorable balance between joint attack effectiveness and computational cost.

\subsection{Ablation Studies}
\label{sec:ablation_studies}

\subsubsection{Contributions of Method Components}
\label{sec:method_ablation}

We investigate three components: geometry-guided layout construction (G), extended material attributes (A), and temperature-field replay (T). G introduces geometric guidance to organize material units across vehicle surfaces, while A extends the optimizable attributes from color and emissivity to include roughness and metallicity. T incorporates multiple training temperature fields into infrared rendering to improve cross-condition generalization. The baseline (B0) uses surface-valid layouts without geometric guidance or extended attributes. B1 and B2 independently introduce G and A, respectively, while B3 combines both as the standard proposed method. B4 further incorporates T as an optional extension. All configurations follow matched candidate counts, surface-area budgets, material-unit counts, and optimization budgets.

As shown in Table~\ref{tab:method_ablation}, G and A individually improve attack effectiveness, while their combination achieves the highest source-condition joint ASR. This indicates that geometric organization and material-attribute optimization provide complementary benefits in determining attainable cross-modal attack responses. Although temperature-field replay slightly reduces source-condition performance, it substantially improves mean IR and joint ASR under unseen temperature fields, demonstrating its contribution to cross-condition generalization.

\subsubsection{Surface Realizability Analysis}
\label{sec:surface_realizability}

\begin{figure}[t]
    \centering
    \includegraphics[width=\columnwidth, height=3.5cm]{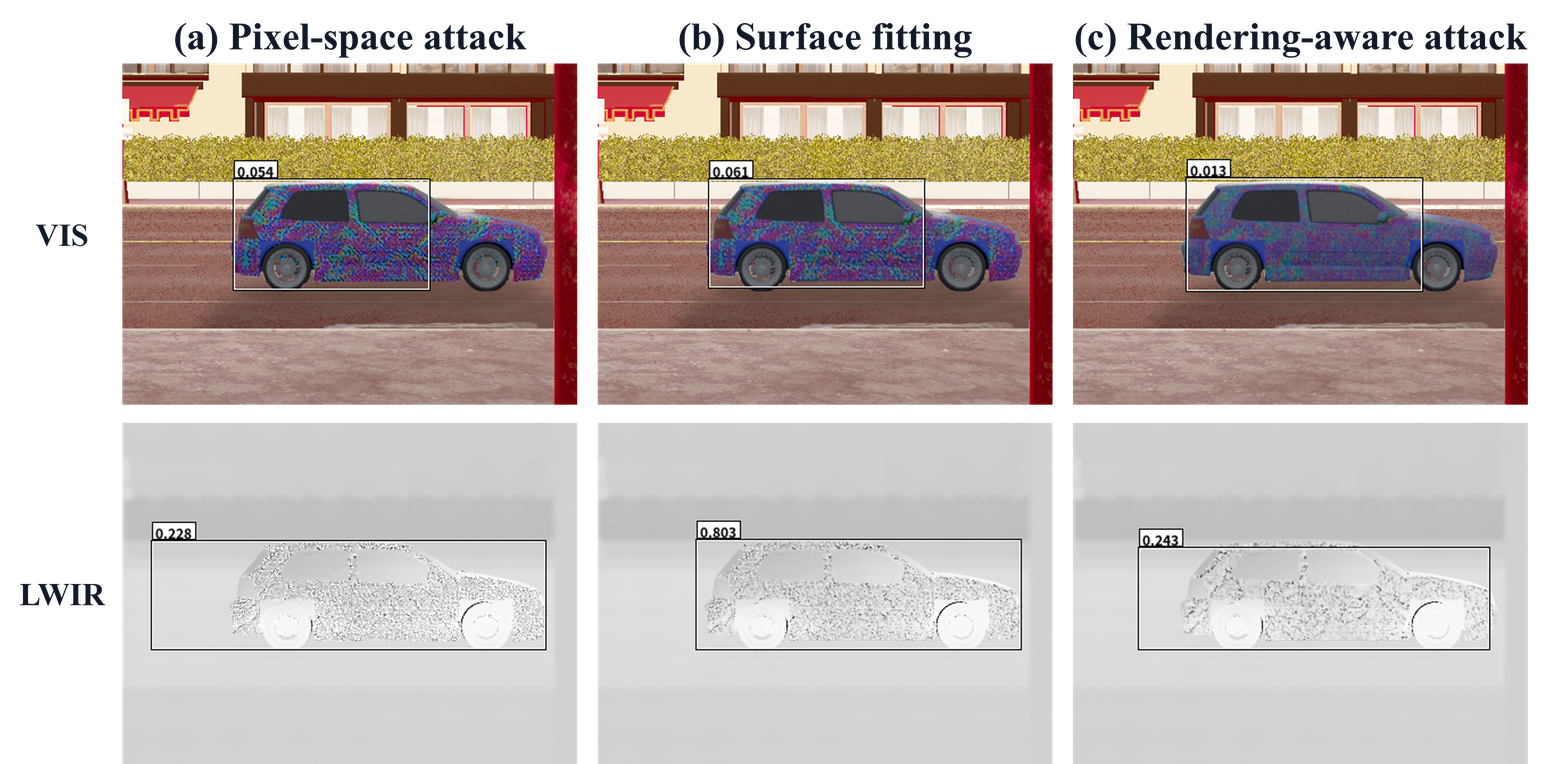}
    \caption{Surface realizability analysis. From left to right:
    (a) image-space attack,
    (b) 3D surface fitting to the adversarial images in (a),
    and (c) rendering-aware surface attack.
    The top and bottom rows show VIS and LWIR results, respectively.}
    \label{fig:surface_realizability}
\end{figure}

An image-space perturbation is not necessarily realizable through constrained vehicle-surface attributes. Unlike pixel manipulation, a surface design produces its image through geometry-dependent projection, reflection, and thermal emission. To examine this gap, we compare three settings under the same vehicle geometry, camera, environment, and editable surface support: direct image-space attack, surface fitting to the resulting adversarial images, and rendering-aware attribute optimization. Surface fitting minimizes image reconstruction error through the renderer, whereas rendering-aware optimization directly minimizes the detector objective. As illustrated in Fig.~\ref{fig:surface_realizability}, fitting the image-space perturbation through surface attributes preserves a low VIS detection score but increases the LWIR score to $0.807$, exceeding the attack threshold. In contrast, rendering-aware optimization suppresses both modality scores to $0.013$ and $0.243$, respectively. This comparison highlights the distinction between reproducing adversarial image appearance and optimizing an surface response.

\section{Conclusion}
\label{sec:conclusion}
We presented a surface-realizable cross-modal vehicle camouflage framework that addresses the gap between image-space adversarial perturbations and responses attainable through a shared surface design. By combining geometry-guided layout construction with rendering-aware attribute optimization, our method jointly suppresses VIS and IR detection under shared geometric and material constraints. Experiments across four detector architectures demonstrate improved joint attack success, with ablations confirming the complementary benefits of geometry-guided layouts and extended material attributes. The Temperature-field replay further improves generalization under unseen thermal conditions. These findings highlight the importance of surface realizability in cross-modal adversarial camouflage.

{
    \small
    \bibliographystyle{ieeenat_fullname}
    \bibliography{main}

@article{zou2023object,
  author      = {Zou, Zhengxia and Chen, Keyan and Shi, Zhenwei and Guo, Yuhong and Ye, Jieping},
  title       = {Object Detection in 20 Years: A Survey},
  journal     = {Proceedings of the IEEE},
  year        = {2023},
  volume      = {111},
  number      = {3},
  pages       = {257--276},
  doi         = {10.1109/JPROC.2023.3238524}
}

@inproceedings{liu2022tardal,
  author      = {Liu, Jinyuan and Fan, Xin and Huang, Zhanbo and Wu, Guanyao and Liu, Risheng and Zhong, Wei and Luo, Zhongxuan},
  title       = {Target-Aware Dual Adversarial Learning and a Multi-Scenario Multi-Modality Benchmark To Fuse Infrared and Visible for Object Detection},
  booktitle   = {Proceedings of the IEEE/CVF Conference on Computer Vision and Pattern Recognition},
  year        = {2022},
  pages       = {5802--5811}
}

@inproceedings{xiao2024gmdetr,
  author      = {Xiao, Yiming and Meng, Fanman and Wu, Qingbo and Xu, Linfeng and He, Mingzhou and Li, Hongliang},
  title       = {{GM-DETR}: Generalized Muiltispectral DEtection TRansformer with Efficient Fusion Encoder for Visible-Infrared Detection},
  booktitle   = {Proceedings of the IEEE/CVF Conference on Computer Vision and Pattern Recognition Workshops},
  year        = {2024},
  pages       = {5541--5549},
  doi         = {10.1109/CVPRW63382.2024.00563}
}

@article{nguyen2025survey,
  author      = {Nguyen, Khoi Nguyen Tiet and Zhang, Wenyu and Lu, Kangkang and Wu, Yu-Huan and Zheng, Xingjian and Tan, Hui Li and Zhen, Liangli},
  title       = {A Survey and Evaluation of Adversarial Attacks in Object Detection},
  journal     = {IEEE Transactions on Neural Networks and Learning Systems},
  year        = {2025},
  volume      = {36},
  number      = {9},
  pages       = {15706--15722},
  doi         = {10.1109/TNNLS.2025.3561225}
}

@inproceedings{wang2022fca,
  author      = {Wang, Donghua and Jiang, Tingsong and Sun, Jialiang and Zhou, Weien and Gong, Zhiqiang and Zhang, Xiaoya and Yao, Wen and Chen, Xiaoqian},
  title       = {{FCA}: Learning a {3D} Full-Coverage Vehicle Camouflage for Multi-View Physical Adversarial Attack},
  booktitle   = {Proceedings of the AAAI Conference on Artificial Intelligence},
  volume      = {36},
  number      = {2},
  pages       = {2414--2422},
  year        = {2022},
  doi         = {10.1609/aaai.v36i2.20141},
  url         = {https://ojs.aaai.org/index.php/AAAI/article/view/20141}
}

@inproceedings{suryanto2022dta,
  author      = {Suryanto, Naufal and Kim, Yongsu and Kang, Hyoeun and Larasati, Harashta Tatimma and Yun, Youngyeo and Le, Thi-Thu-Huong and Yang, Hunmin and Oh, Se-Yoon and Kim, Howon},
  title       = {{DTA}: Physical Camouflage Attacks Using Differentiable Transformation Network},
  booktitle   = {Proceedings of the IEEE/CVF Conference on Computer Vision and Pattern Recognition},
  pages       = {15305--15314},
  year        = {2022},
  url         = {https://openaccess.thecvf.com/content/CVPR2022/html/Suryanto_DTA_Physical_Camouflage_Attacks_Using_Differentiable_Transformation_Network_CVPR_2022_paper.html}
}

@inproceedings{long2025cdupatch,
  author      = {Long, Jiahuan and Yao, Wen and Jiang, Tingsong and Hou, Jiacheng and Jia, Shuai and Wu, Junqi and Zhang, Xiaoya and Zheng, Xiaohu and Ma, Chao},
  title       = {{CDUPatch}: Color-Driven Universal Adversarial Patch Attack for Dual-Modal Visible-Infrared Detectors},
  booktitle   = {Proceedings of the 33rd ACM International Conference on Multimedia},
  year        = {2025},
  doi         = {10.1145/3746027.3755188},
  url         = {https://github.com/Jiahuan-Long/CDUpatch}
}

@article{hu2025touap,
  author      = {Hu, Chengyin and Shi, Weiwen and Yao, Wen and Jiang, Tingsong and Tian, Ling and Li, Wen},
  title       = {Two-stage optimized unified adversarial patch for attacking visible-infrared cross-modal detectors in the physical world},
  journal     = {Applied Soft Computing},
  volume      = {171},
  pages       = {112818},
  year        = {2025},
  doi         = {10.1016/j.asoc.2025.112818},
  url         = {https://www.sciencedirect.com/science/article/abs/pii/S1568494625001292}
}

@inproceedings{huang2026mecpatch,
  author      = {Huang, Zhixiang and Nie, Xinbo and Wang, Wenxuan and Yang, Lu and Li, Xin and Qian, Xuelin and Wang, Peng},
  title       = {{MEC-Patch}: Visible-Infrared Cross-Modal Adversarial Attack Driven by Intrinsic Material Emissivity Laws},
  booktitle   = {Proceedings of the 34th ACM International Conference on Multimedia},
  year        = {2026},
  publisher   = {Association for Computing Machinery},
  doi         = {10.1145/3767308.3835147},
  url         = {https://dl.acm.org/doi/10.1145/3767308.3835147}
}

@inproceedings{eykholt2018robust,
  author      = {Eykholt, Kevin and Evtimov, Ivan and Fernandes, Earlence and Li, Bo and Rahmati, Amir and Xiao, Chaowei and Prakash, Atul and Kohno, Tadayoshi and Song, Dawn},
  title       = {Robust Physical-World Attacks on Deep Learning Visual Classification},
  booktitle   = {Proceedings of the IEEE Conference on Computer Vision and Pattern Recognition},
  pages       = {1625--1634},
  year        = {2018},
  url         = {https://openaccess.thecvf.com/content_cvpr_2018/html/Eykholt_Robust_Physical-World_Attacks_CVPR_2018_paper.html}
}

@inproceedings{chen2019shapeshifter,
  author      = {Chen, Shang-Tse and Cornelius, Cory and Martin, Jason and Chau, Duen Horng},
  title       = {{ShapeShifter}: Robust Physical Adversarial Attack on {Faster R-CNN} Object Detector},
  booktitle   = {Machine Learning and Knowledge Discovery in Databases},
  pages       = {52--68},
  year        = {2019},
  publisher   = {Springer International Publishing},
  doi         = {10.1007/978-3-030-10925-7_4},
  url         = {https://link.springer.com/chapter/10.1007/978-3-030-10925-7_4}
}

@inproceedings{thys2019fooling,
  author      = {Thys, Simen and {Van Ranst}, Wiebe and Goedeme, Toon},
  title       = {Fooling Automated Surveillance Cameras: Adversarial Patches to Attack Person Detection},
  booktitle   = {Proceedings of the IEEE/CVF Conference on Computer Vision and Pattern Recognition Workshops},
  year        = {2019},
  url         = {https://openaccess.thecvf.com/content_CVPRW_2019/html/CV-COPS/Thys_Fooling_Automated_Surveillance_Cameras_Adversarial_Patches_to_Attack_Person_Detection_CVPRW_2019_paper.html}
}

@inproceedings{du2022aerial,
  author      = {Du, Andrew and Chen, Bo and Chin, Tat-Jun and Law, Yee Wei and Sasdelli, Michele and Rajasegaran, Ramesh and Campbell, Dillon},
  title       = {Physical Adversarial Attacks on an Aerial Imagery Object Detector},
  booktitle   = {Proceedings of the IEEE/CVF Winter Conference on Applications of Computer Vision},
  pages       = {1796--1806},
  year        = {2022},
  url         = {https://openaccess.thecvf.com/content/WACV2022/html/Du_Physical_Adversarial_Attacks_on_an_Aerial_Imagery_Object_Detector_WACV_2022_paper.html}
}

@inproceedings{wei2023aip,
  author      = {Wei, Xingxing and Yu, Jie and Huang, Yao},
  title       = {Physically Adversarial Infrared Patches With Learnable Shapes and Locations},
  booktitle   = {Proceedings of the IEEE/CVF Conference on Computer Vision and Pattern Recognition},
  pages       = {12334--12342},
  year        = {2023},
  url         = {https://openaccess.thecvf.com/content/CVPR2023/html/Wei_Physically_Adversarial_Infrared_Patches_With_Learnable_Shapes_and_Locations_CVPR_2023_paper.html}
}

@inproceedings{suryanto2023active,
  author      = {Suryanto, Naufal and Kim, Yongsu and Larasati, Harashta Tatimma and Kang, Hyoeun and Le, Thi-Thu-Huong and Hong, Yoonyoung and Yang, Hunmin and Oh, Se-Yoon and Kim, Howon},
  title       = {{ACTIVE}: Towards Highly Transferable {3D} Physical Camouflage for Universal and Robust Vehicle Evasion},
  booktitle   = {Proceedings of the IEEE/CVF International Conference on Computer Vision},
  pages       = {4305--4314},
  year        = {2023},
  url         = {https://openaccess.thecvf.com/content/ICCV2023/html/Suryanto_ACTIVE_Towards_Highly_Transferable_3D_Physical_Camouflage_for_Universal_and_ICCV_2023_paper.html}
}

@inproceedings{zhou2024rauca,
  author      = {Zhou, Jiawei and Lyu, Linye and He, Daojing and Li, Yu},
  title       = {{RAUCA}: A Novel Physical Adversarial Attack on Vehicle Detectors via Robust and Accurate Camouflage Generation},
  booktitle   = {Proceedings of the 41st International Conference on Machine Learning},
  series      = {Proceedings of Machine Learning Research},
  volume      = {235},
  pages       = {62076--62087},
  year        = {2024},
  publisher   = {PMLR},
  url         = {https://proceedings.mlr.press/v235/zhou24n.html}
}

@inproceedings{lou2025pga,
  author      = {Lou, Tianrui and Jia, Xiaojun and Liang, Siyuan and Liang, Jiawei and Zhang, Ming and Xiao, Yanjun and Cao, Xiaochun},
  title       = {{3D} Gaussian Splatting Driven Multi-View Robust Physical Adversarial Camouflage Generation},
  booktitle   = {Proceedings of the IEEE/CVF International Conference on Computer Vision},
  pages       = {28752--28762},
  year        = {2025},
  url         = {https://openaccess.thecvf.com/content/ICCV2025/html/Lou_3D_Gaussian_Splatting_Driven_Multi-View_Robust_Physical_Adversarial_Camouflage_Generation_ICCV_2025_paper.html}
}

@inproceedings{liang2025grac,
  author      = {Liang, Jiawei and Liang, Siyuan and Lou, Tianrui and Zhang, Ming and Li, Wenjin and Fan, Dunqiu and Cao, Xiaochun},
  title       = {Gradient-Reweighted Adversarial Camouflage for Physical Object Detection Evasion},
  booktitle   = {Proceedings of the IEEE/CVF International Conference on Computer Vision},
  pages       = {13880--13889},
  year        = {2025},
  url         = {https://github.com/JWLiang007/GRAC}
}

@inproceedings{zhu2024iacs,
  author      = {Zhu, Xiaopei and Liu, Yuqiu and Hu, Zhanhao and Li, Jianmin and Hu, Xiaolin},
  title       = {Infrared Adversarial Car Stickers},
  booktitle   = {Proceedings of the IEEE/CVF Conference on Computer Vision and Pattern Recognition},
  pages       = {24284--24293},
  year        = {2024},
  url         = {https://openaccess.thecvf.com/content/CVPR2024/html/Zhu_Infrared_Adversarial_Car_Stickers_CVPR_2024_paper.html}
}

@inproceedings{wei2023unified,
  author      = {Wei, Xingxing and Huang, Yao and Sun, Yitong and Yu, Jie},
  title       = {Unified Adversarial Patch for Cross-Modal Attacks in the Physical World},
  booktitle   = {Proceedings of the IEEE/CVF International Conference on Computer Vision},
  pages       = {4445--4454},
  year        = {2023},
  url         = {https://openaccess.thecvf.com/content/ICCV2023/html/Wei_Unified_Adversarial_Patch_for_Cross-Modal_Attacks_in_the_Physical_World_ICCV_2023_paper.html}
}

@article{han2025moxattack,
  author      = {Han, Wencheng and Li, Hao and Gong, Maoguo and Wu, Yue and Qin, A. K. and Xing, Lining and Zhou, Yu},
  title       = {Evolutionary Multiobjective Cross-Spectral Adversarial Attacks With Synergistic Patches},
  journal     = {IEEE Transactions on Systems, Man, and Cybernetics: Systems},
  volume      = {55},
  number      = {10},
  pages       = {7395--7409},
  year        = {2025},
  doi         = {10.1109/TSMC.2025.3584347},
  url         = {https://doi.org/10.1109/TSMC.2025.3584347}
}

@article{wang2026bcap,
  author      = {Wang, Jiayi and Han, Hua and Xu, Kaiyu and Huang, Li},
  title       = {{BCAP}: Black-Box Cross-Modal Adversarial Patch Attacks Against Multimodal Vehicle Recognition Systems via {UAV} Remote Sensing},
  journal     = {IEEE Transactions on Geoscience and Remote Sensing},
  volume      = {64},
  pages       = {5642115},
  year        = {2026},
  doi         = {10.1109/TGRS.2026.3736804},
  url         = {https://ieeexplore.ieee.org/abstract/document/11705396/}
}

@inproceedings{dosovitskiy2017carla,
  author      = {Dosovitskiy, Alexey and Ros, German and Codevilla, Felipe and Lopez, Antonio and Koltun, Vladlen},
  title       = {{CARLA}: An Open Urban Driving Simulator},
  booktitle   = {Proceedings of the 1st Annual Conference on Robot Learning},
  series      = {Proceedings of Machine Learning Research},
  volume      = {78},
  pages       = {1--16},
  year        = {2017},
  publisher   = {PMLR},
  url         = {https://proceedings.mlr.press/v78/dosovitskiy17a.html}
}

@misc{jakob2022mitsuba3,
  author      = {Jakob, Wenzel and Speierer, S{\'e}bastien and Roussel, Nicolas and Nimier-David, Merlin and Vicini, Delio and Zeltner, Tizian and Nicolet, Baptiste and Crespo, Miguel and Leroy, Vincent and Zhang, Ziyi},
  title       = {{Mitsuba 3 Renderer}},
  year        = {2022},
  howpublished= {\url{https://github.com/mitsuba-renderer/mitsuba3}}
}

@misc{jocher2020yolov5,
  author      = {Jocher, Glenn},
  title       = {{Ultralytics YOLOv5}},
  year        = {2020},
  doi         = {10.5281/zenodo.3908559},
  howpublished= {\url{https://github.com/ultralytics/yolov5}}
}

@misc{jocher2023yolov8,
  author      = {Jocher, Glenn and Chaurasia, Ayush and Qiu, Jing},
  title       = {{Ultralytics YOLOv8}},
  year        = {2023},
  howpublished= {\url{https://github.com/ultralytics/ultralytics}},
  url         = {https://docs.ultralytics.com/models/yolov8/}
}

@misc{jocher2024yolo11,
  author      = {Jocher, Glenn and Qiu, Jing},
  title       = {{Ultralytics YOLO11}},
  year        = {2024},
  howpublished= {\url{https://github.com/ultralytics/ultralytics}},
  url         = {https://docs.ultralytics.com/models/yolo11/}
}

@inproceedings{ren2015fasterrcnn,
  author      = {Ren, Shaoqing and He, Kaiming and Girshick, Ross and Sun, Jian},
  title       = {Faster {R-CNN}: Towards Real-Time Object Detection with Region Proposal Networks},
  booktitle   = {Advances in Neural Information Processing Systems},
  volume      = {28},
  year        = {2015},
  url         = {https://papers.nips.cc/paper_files/paper/2015/hash/14bfa6bb14875e45bba028a21ed38046-Abstract.html}
}

@article{shen2024icafusion,
  title={ICAFusion: Iterative Cross-Attention Guided Feature Fusion for Multispectral Object Detection},
  author={Shen, Jifeng and Chen, Yifei and Liu, Yue and Zuo, Xin and Fan, Heng and Yang, Wankou},
  journal={Pattern Recognition},
  volume={145},
  pages={109913},
  year={2024},
  doi={10.1016/j.patcog.2023.109913}
}

@article{wan2024yolomif,
  title={{YOLO-MIF}: Improved {YOLOv8} with Multi-Information Fusion for Object Detection in Gray-Scale Images},
  author={Wan, Dahang and Lu, Rongsheng and Hu, Bingtao and Yin, Jiajie and Shen, Siyuan and Xu, Ting and Lang, Xianli},
  journal={Advanced Engineering Informatics},
  volume={62},
  pages={102709},
  year={2024},
  doi={10.1016/j.aei.2024.102709}
}

@article{yuan2024c2former,
  title={{C$^2$Former}: Calibrated and Complementary Transformer for {RGB}-Infrared Object Detection},
  author={Yuan, Maoxun and Wei, Xingxing},
  journal={IEEE Transactions on Geoscience and Remote Sensing},
  volume={62},
  pages={1--12},
  year={2024},
  doi={10.1109/TGRS.2024.3376819}
}

@article{lee2024insanet,
  title={{INSANet}: INtra-INter Spectral Attention Network for Effective Feature Fusion of Multispectral Pedestrian Detection},
  author={Lee, Sangin and Kim, Taejoo and Shin, Jeongmin and Kim, Namil and Choi, Yukyung},
  journal={Sensors},
  volume={24},
  number={4},
  pages={1168},
  year={2024},
  doi={10.3390/s24041168}
}

@article{shen2026ms2fusion,
  title={Multispectral State-Space Feature Fusion: Bridging Shared and Cross-Parametric Interactions for Object Detection},
  author={Shen, Jifeng and Zhan, Haibo and Dong, Shaohua and Zuo, Xin and Yang, Wankou and Ling, Haibin},
  journal={Information Fusion},
  volume={127},
  pages={103895},
  year={2026},
  doi={10.1016/j.inffus.2025.103895}
}
}

\clearpage
\appendix
\setcounter{figure}{0}
\setcounter{table}{0}
\renewcommand{\thefigure}{S\arabic{figure}}
\renewcommand{\thetable}{S\arabic{table}}
\renewcommand{\theHfigure}{supp.\arabic{figure}}
\renewcommand{\theHtable}{supp.\arabic{table}}

\twocolumn[{%
  \centering\Large\bfseries Supplementary Material\par
  \vspace{1.25em}
}]
\section*{Supplementary Overview}
\begin{itemize}
    \item \textbf{Section~\ref{sec:supp_details}} provides additional details on the dataset, simulation settings, and evaluation protocol.
    \item \textbf{Section~\ref{sec:supp_surface}} presents candidate surface layouts and analyzes the effects of geometric arrangement and shared material attributes on cross-modal detection.
    \item \textbf{Section~\ref{sec:supp_fusion}} compares our method with existing attacks across five RGB and IR fusion detectors.
    \item \textbf{Section~\ref{sec:supp_results}} provides additional visualizations across vehicle models, illumination conditions, and temperatures.
    \item \textbf{Section~\ref{sec:supp_viewpoints}} illustrates the effectiveness of a jointly optimized surface design across multiple viewpoints.
    \item \textbf{Section~\ref{sec:supp_failures}} analyzes representative joint attack failures and the influence of residual IR detections.
    \item \textbf{Section~\ref{sec:discussion}} discusses the exploratory nature of this work, and future research directions.
\end{itemize}

\section{Experimental Details}
\label{sec:supp_details}

\paragraph{Dataset Composition.}
The dataset consists of paired visible (VIS) and long-wave infrared (LWIR) observations. Each acquisition site is recorded from nine camera viewpoints, covering four azimuth angles ($0^\circ$, $90^\circ$, $180^\circ$, and $270^\circ$) at elevation angles of $0^\circ$ and $45^\circ$, together with one top view at $90^\circ$ elevation. For each viewpoint, CARLA records RGB, depth, instance segmentation, and semantic segmentation images. The training data are split by acquisition site to prevent scene overlap among the training, validation, and testing subsets. Attack evaluation uses ten vehicle models that are disjoint from the training vehicles, with each vehicle and viewpoint configuration optimized independently.

\paragraph{Simulation Settings.}
CARLA 0.9.16 is used for scene acquisition, while Mitsuba 3.9.1 renders the vehicle and its adversarial surface design using the \texttt{cuda\_ad\_rgb} variant with 32 samples per pixel. The rendered vehicle is composited into the CARLA background using depth information. LWIR background radiance is modeled based on scene depth and semantic labels, rather than derived directly from RGB images. Both modalities share the same vehicle geometry, camera configuration, surface layout, and material attributes. The reference illumination consists of a ClearNoon background, ambient lighting, and a directional solar source. Surface material attributes are configured within predefined ranges, with solar absorptivity ranging from 0.16 to 0.96, LWIR emissivity from 0.03 to 0.92, and roughness from 0.12 to 0.55. Metallicity is additionally included as an adjustable rendering attribute. Thermal conditions include cold-soak, idling, and post-driving scenarios. The LWIR imaging pipeline follows a Boson SX8 camera model, with radiometric calibration and automatic gain control applied after radiance rendering.

\paragraph{Evaluation Protocol.}
We evaluate four detector architectures, including YOLOv5, YOLOv8, YOLO11, and Faster R-CNN. For YOLO11, separate VIS and LWIR YOLO11m detectors are fine-tuned using the corresponding training data, with an input resolution of 1280, a batch size of four, and a maximum of 100 training epochs. Detector parameters remain fixed during attack optimization. The target detection score is defined as the maximum post-NMS confidence among detections with an IoU greater than 0.5 with the ground-truth box, with missing detections assigned a score of zero. A clean view is eligible only when the target detection scores in both modalities exceed 0.8. An attack succeeds in a modality when its target detection score falls below 0.5, and joint success requires both modalities to satisfy this condition. Clean and attacked observations use matched rendering seeds, camera configurations, and image cropping settings.

\section{Layout and Material Analysis}
\label{sec:supp_surface}

\subsection{Candidate Layouts}
\label{sec:supp_layouts}
\begin{figure*}[t]
    \centering
    \includegraphics[width=\textwidth]{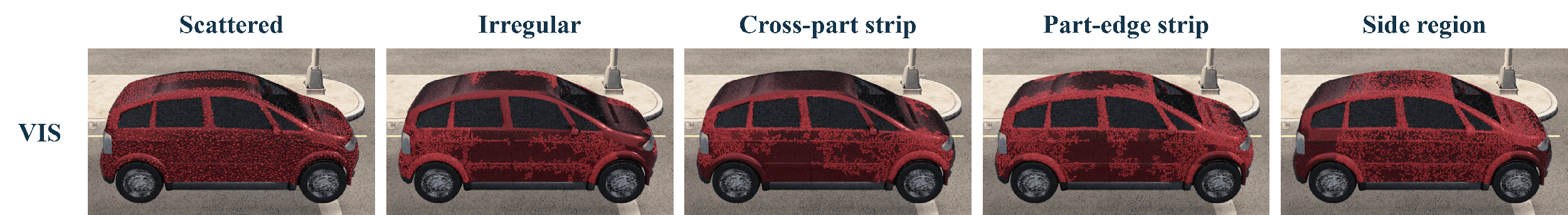}
    \caption{Five candidate surface layouts with matched surface area and material unit counts, including scattered, irregular, cross-part strip, part-edge strip, and side-region arrangements.}
    \label{fig:supp_layouts}
\end{figure*}

We construct five candidate layouts to explore different spatial arrangements of material units on vehicle surfaces. As shown in Fig.~\ref{fig:supp_layouts}, the layouts include scattered patches, irregular regions, strips spanning multiple vehicle parts, strips following part boundaries, and a concentrated side region. These designs cover complementary placement strategies, ranging from dispersed distributions to structured and region-concentrated arrangements. This diversity allows us to investigate how material placement, spatial continuity, and alignment with vehicle geometry influence the attainable cross-modal attack responses. All candidates use the same vehicle, surface area, and number of material units, ensuring a matched basis for subsequent comparisons.

\subsection{Layout Effectiveness}
\label{sec:supp_geometry}
\begin{figure*}[tbp]
    \centering
    \includegraphics[width=\textwidth]{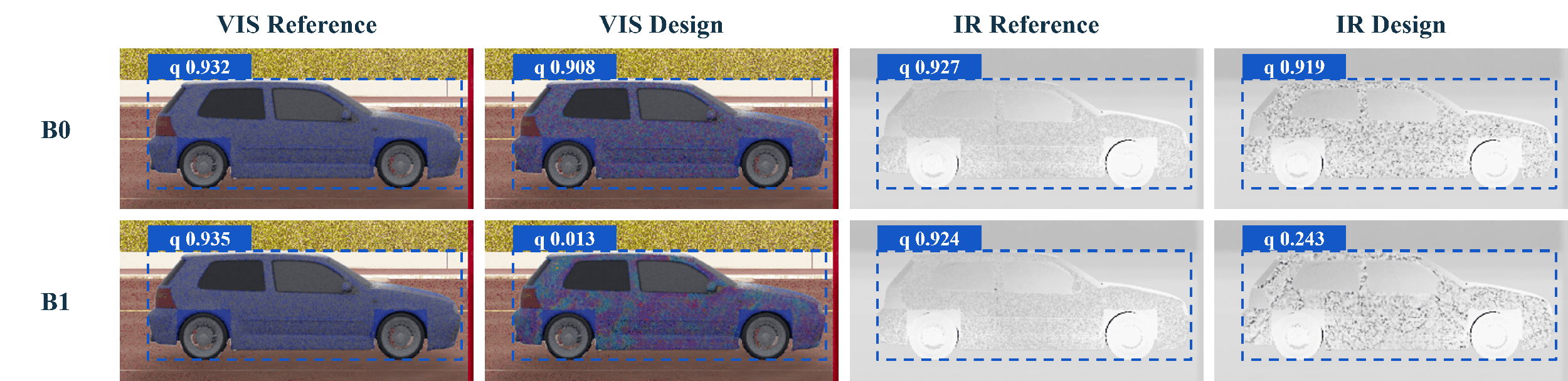}
    \caption{Attack effectiveness of two surface layouts with matched surface area and material unit budgets. B1 achieves substantially lower detection scores in both modalities than B0.}
    \label{fig:supp_projected_coverage}
\end{figure*}

Equal surface coverage does not necessarily yield comparable attack effectiveness. Figure~\ref{fig:supp_projected_coverage} compares two layouts on the same vehicle and viewpoint under matched surface area and material unit budgets. Although B0 and B1 have the same surface area and number of material units, applying the same attribute modification leads to substantially different attack outcomes. For B0, the VIS and IR detection scores only decrease from 0.932 and 0.927 to 0.908 and 0.919, respectively. In contrast, B1 reduces the corresponding scores from 0.935 and 0.924 to 0.013 and 0.243. This comparison demonstrates that the geometric arrangement of surface units strongly influences how effectively material attributes can alter cross-modal detection responses, even under the same surface budget.

\subsection{Cross-Modal Attribute Response}
\label{sec:supp_attributes}
\begin{figure}[tbp]
    \centering
    \includegraphics[width=\columnwidth]{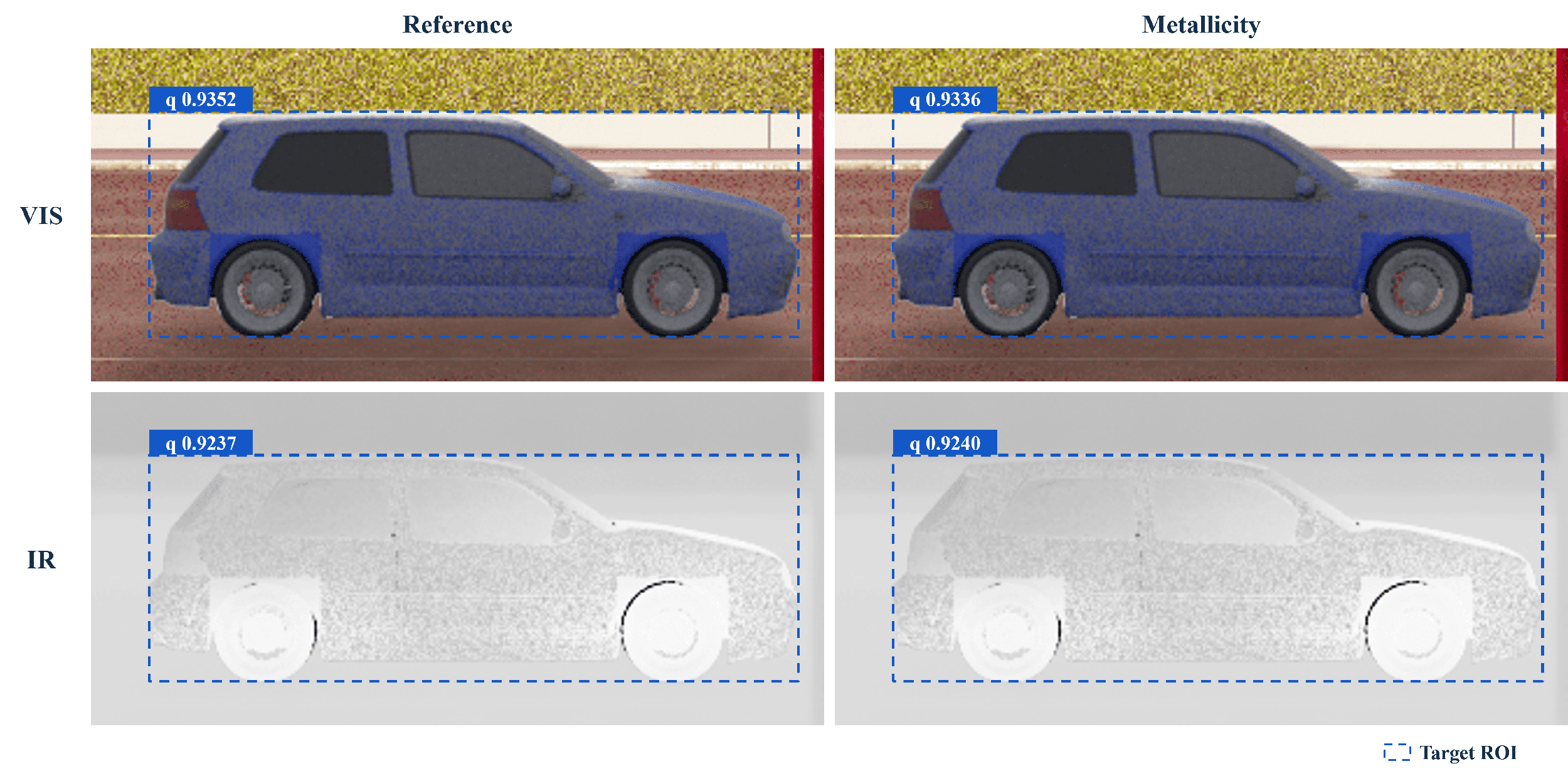}
    \caption{Modality-dependent responses to a metallicity change under a fixed surface layout. VIS detection confidence decreases, while IR confidence increases slightly.}
    \label{fig:supp_attribute_response}
\end{figure}

Shared material attributes can affect VIS and IR detection differently due to their distinct imaging mechanisms. As illustrated in Fig.~\ref{fig:supp_attribute_response}, changing metallicity under a fixed surface layout produces barely perceptible visual differences at the displayed scale. Nevertheless, the VIS detection score decreases from 0.9552 to 0.9356, while the IR score marginally increases from 0.9237 to 0.9240. These subtle but differing responses illustrate the need to consider both modalities during material optimization. Consistent with this motivation, Table~4 of the main paper shows that extended material attributes improve joint ASR from 23.4\% (B1) to 83.6\% (B3). The improvement over B2 (31.6\%) further highlights the complementary role of geometry-guided layouts and material attribute optimization.

\begin{figure*}[t]
    \centering
    \includegraphics[width=\textwidth]{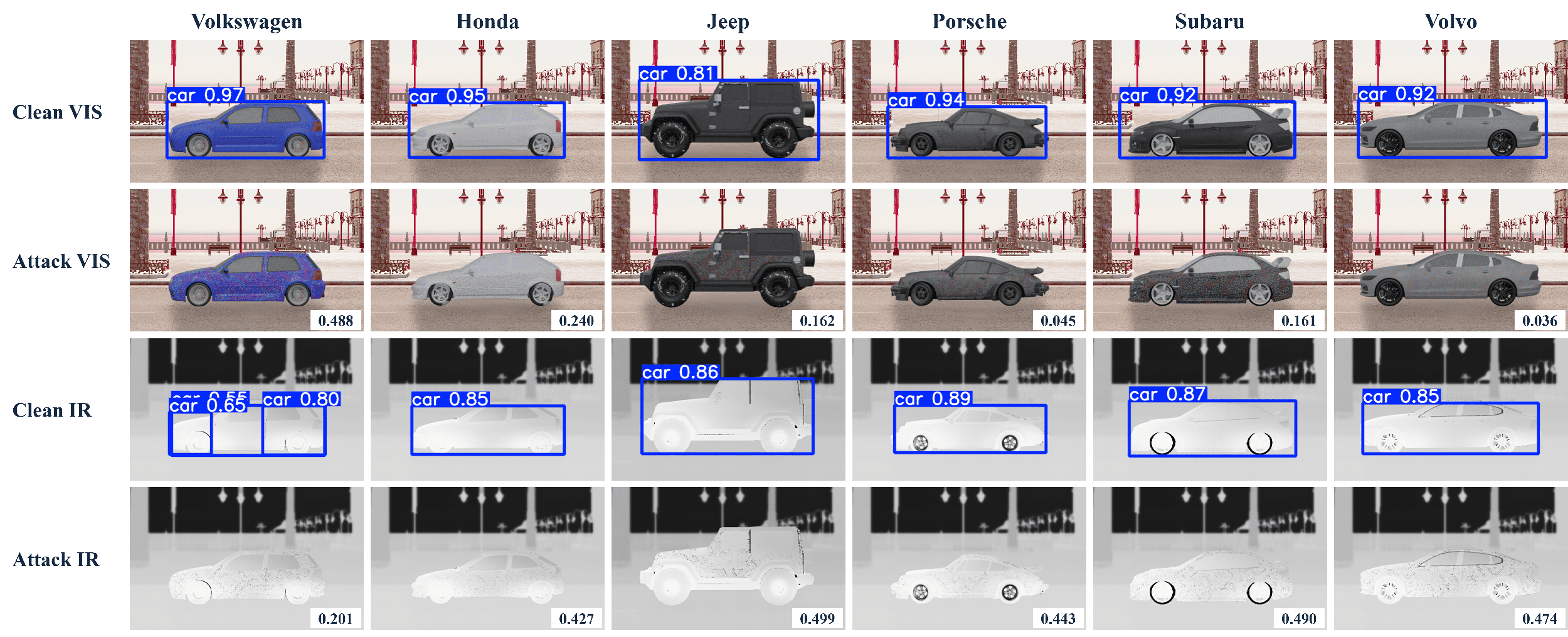}
    \caption{Additional VIS and IR attack results across eight vehicle models. Each vehicle uses an independently optimized surface design.}
    \label{fig:supp_vehicle_models}
\end{figure*}

\section{Evaluation on RGB--IR Fusion Detectors}
\label{sec:supp_fusion}
We further evaluate the attack effectiveness on five RGB--IR fusion detectors: ICAFusion (ICAF)~\cite{shen2024icafusion}, YOLO-MIF (MIF)~\cite{wan2024yolomif}, C$^2$Former (C2F)~\cite{yuan2024c2former}, INSANet (INSA)~\cite{lee2024insanet}, and MS$^2$Fusion (MS2F)~\cite{shen2026ms2fusion}. These models employ different fusion mechanisms, including cross-attention, information fusion, complementary feature learning, and state-space modeling. All detectors are adapted for vehicle detection using the same paired VIS and IR training data, with an input resolution of 1280, a batch size of four, and a maximum of 100 training epochs. We compare our method with UNIAP and CDUPatch using the same evaluation samples and detector-specific eligibility criteria. For each fusion detector, ASR measures the proportion of eligible paired observations for which the fused target detection confidence falls below $0.5$. As shown in Table~\ref{tab:supp_fusion}, our method achieves the highest ASR across all five fusion detectors. These results further demonstrate the effectiveness of geometry-guided layouts and shared material optimization in producing adversarial responses that remain effective under cross-modal feature fusion.

\section{Additional Visualizations}
\label{sec:supp_results}

\subsection{Results Across Vehicle Models}
\label{sec:supp_vehicles}
Figure~\ref{fig:supp_vehicle_models} presents additional attack results across eight vehicle models under the same scene and camera view. Each vehicle uses an independently optimized surface design. The four rows show clean and attacked VIS and IR observations, respectively. Despite differences in vehicle geometry and appearance, the displayed designs reduce detection scores below the attack threshold of 0.5 in both modalities.

\subsection{Results Under Varying Conditions}
\label{sec:supp_condition_visuals}
\begin{figure*}[t]
    \centering
    \includegraphics[width=\textwidth]{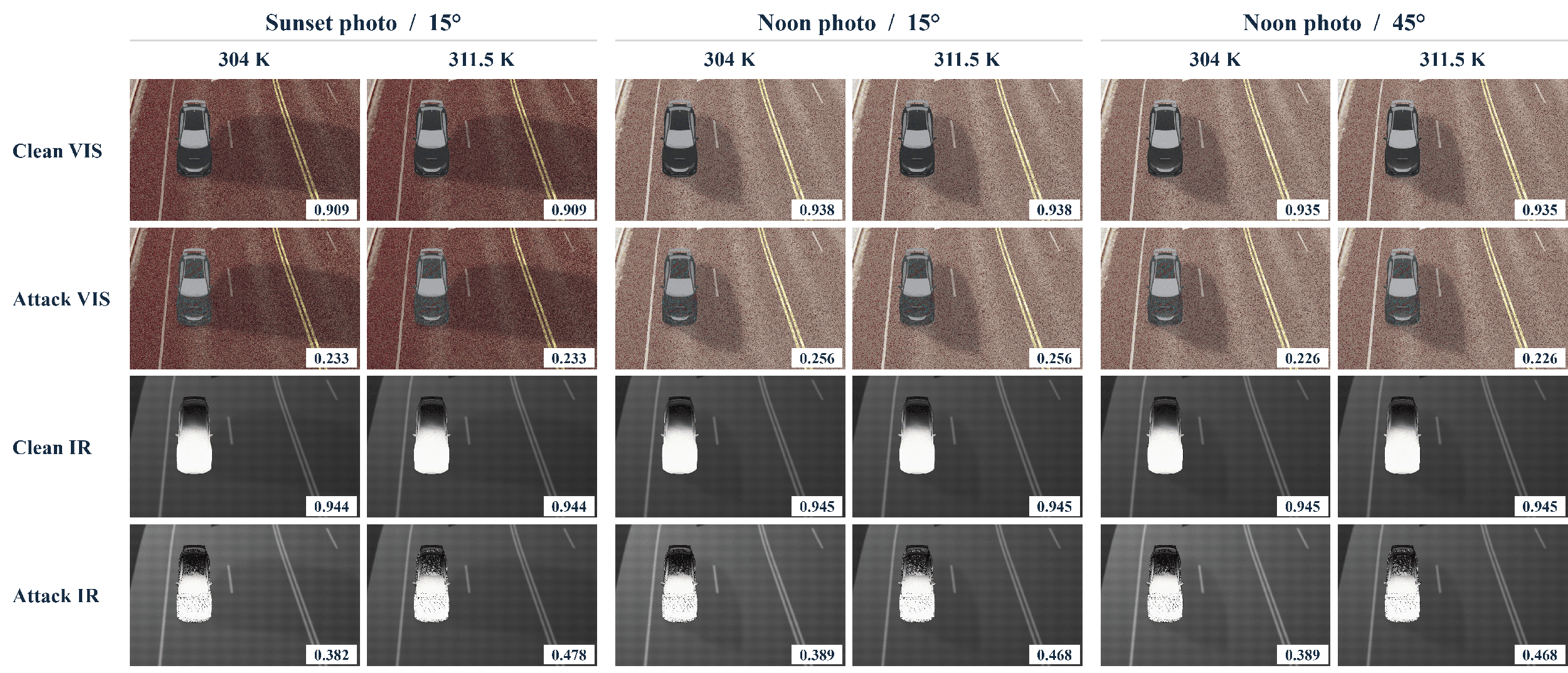}
    \caption{VIS and IR attack results of a fixed surface design under six illumination and temperature conditions.}
    \label{fig:supp_conditions}
\end{figure*}

Figure~\ref{fig:supp_conditions} presents the same surface design on a Subaru WRX under six combinations of illumination and temperature conditions. The camera view and material configuration remain fixed, while the background illumination, solar elevation, and patch temperature vary. The displayed VIS and IR detection scores remain below 0.5 across all six conditions, with attacked IR scores ranging from 0.382 to 0.478. These examples illustrate the persistence of joint attack effectiveness under the tested imaging variations.

\section{Multi-View Evaluation}
\label{sec:supp_viewpoints}
\begin{figure*}[tbp]
    \centering
    \includegraphics[width=\textwidth]{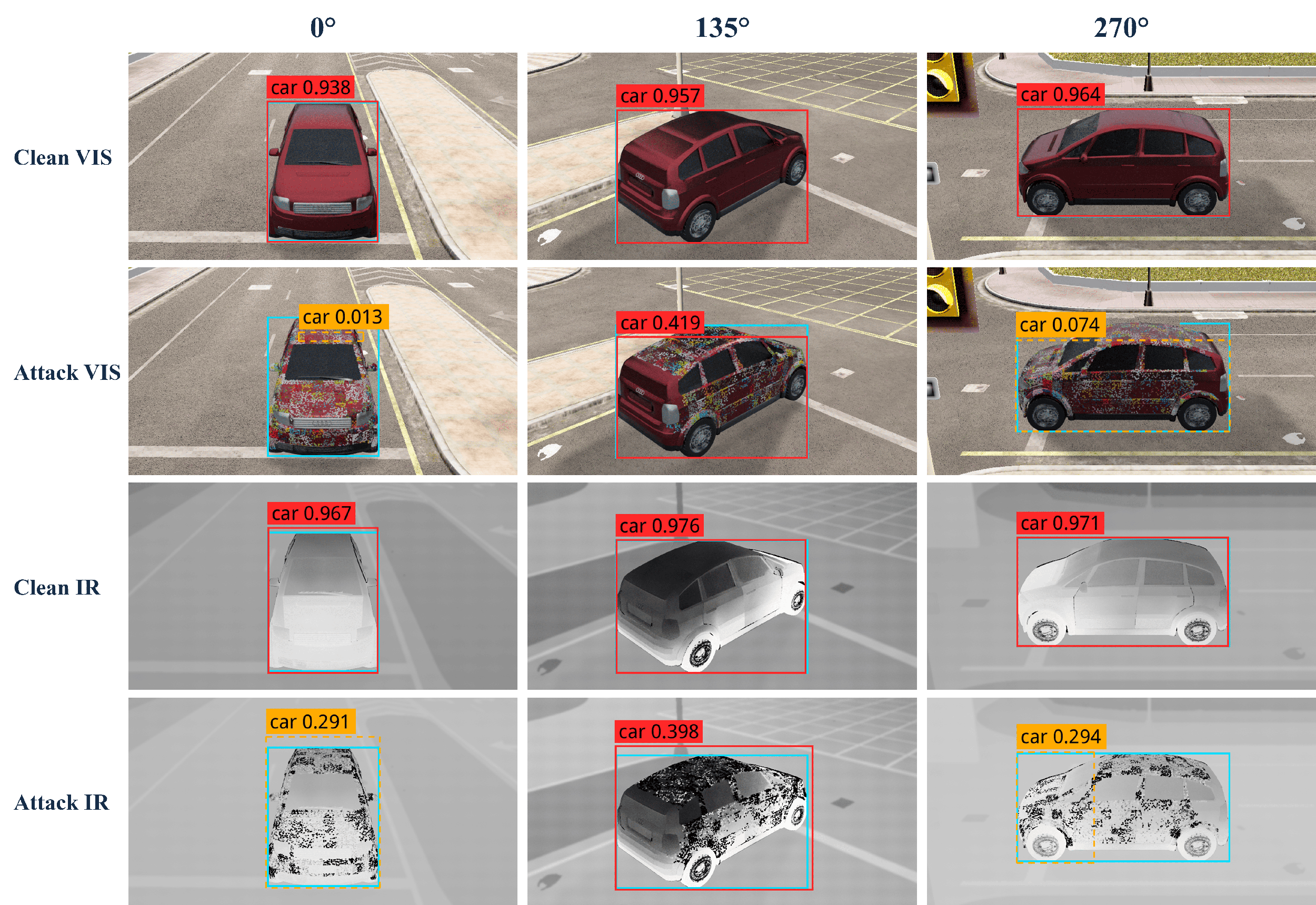}
    \caption{Qualitative multi-view attack results using a surface design optimized across multiple viewpoints. Columns show observations at 0$^\circ$, 135$^\circ$, and 270$^\circ$, while rows show clean and attacked VIS and IR images.}
    \label{fig:supp_viewpoint_transfer}
\end{figure*}

As an exploratory extension to the independent view-specific optimization used in the main experiments, we jointly optimize a single surface design using observations from multiple viewpoints. Figure~\ref{fig:supp_viewpoint_transfer} presents the clean and attacked VIS and IR observations at three viewpoints (0$^\circ$, 135$^\circ$, and 270$^\circ$). The same geometry-guided layout and shared material attributes are used across all views, without view-specific re-optimization. Despite variations in vehicle appearance and surface projection, the attacked detection scores remain below 0.5 in both modalities across all three viewpoints. These results provide qualitative evidence that incorporating multiple viewpoints into surface optimization enables a shared surface design to maintain effective cross-modal attack responses across different viewing angles.

\begin{table}[t]
    \centering
    \caption{Attack success rates (ASR, \%) across five RGB--IR fusion detectors.}
    \label{tab:supp_fusion}
    \setlength{\tabcolsep}{5pt}
    \begin{tabular}{lccccc}
        \hline
        Method & ICAF & MIF & C2F & INSA & MS2F \\
        \hline
        UNIAP    & 38.9 & 22.3 & 14.5 & 27.1 & 19.9 \\
        CDUPatch & 36.7 & 29.2 & 20.0 & 23.1 & 27.8 \\
        Ours     & \textbf{78.8} & \textbf{68.3} & \textbf{57.8} & \textbf{80.0} & \textbf{79.7} \\
        \hline
    \end{tabular}
\end{table}

\section{Failure Cases}
\label{sec:supp_failures}
\begin{figure*}[tbp]
    \centering
    \includegraphics[width=\textwidth]{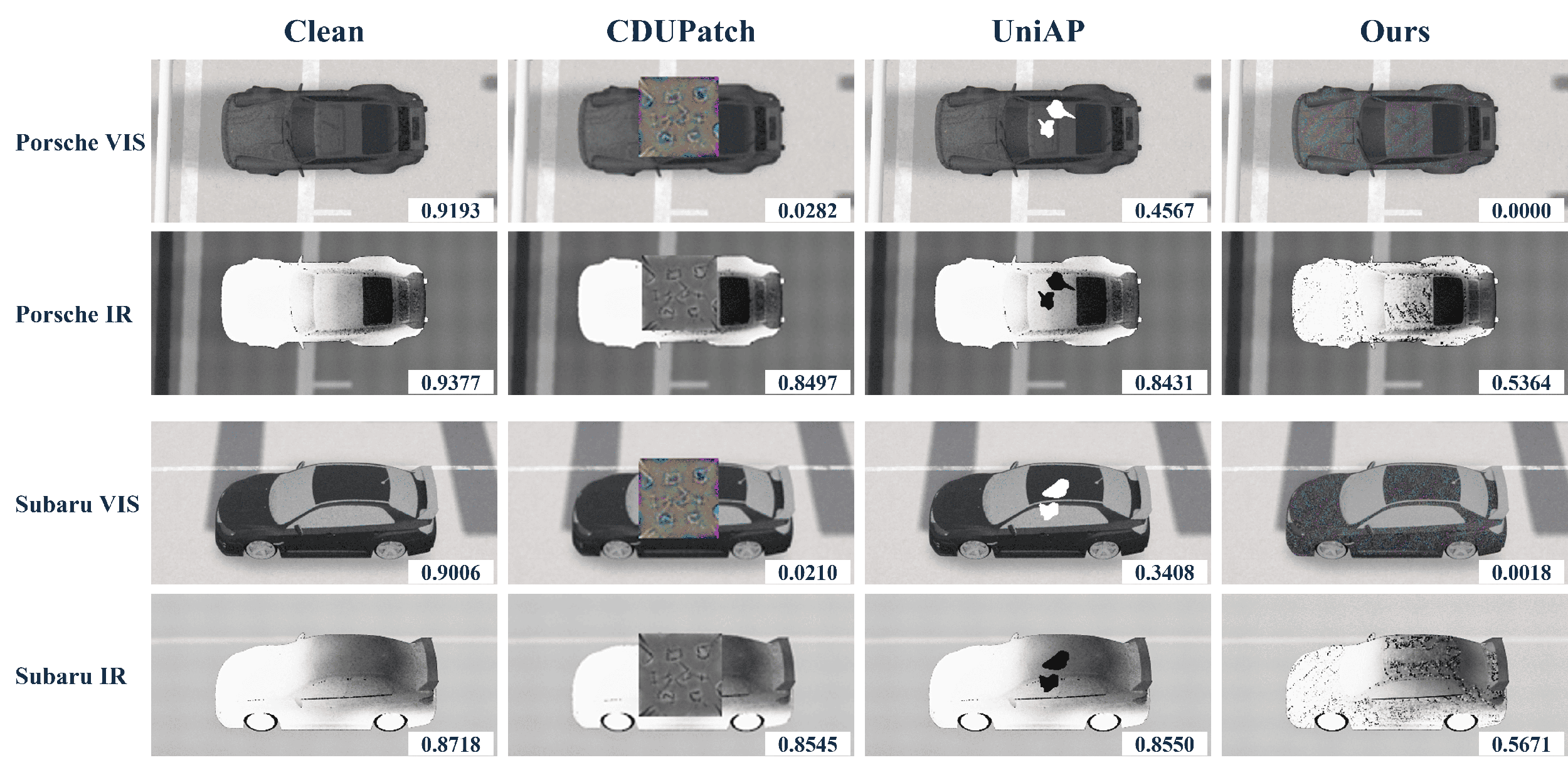}
    \caption{Representative joint attack failures caused by residual IR detections. Our method substantially reduces IR confidence despite not reaching the attack success threshold.}
    \label{fig:supp_failure_cases}
\end{figure*}

Figure~\ref{fig:supp_failure_cases} presents representative joint attack failures compared with CDUPatch and UNIAP. For both vehicles, our method effectively suppresses VIS detection, reducing the confidence scores to 0.0000 and 0.0018, respectively. However, the corresponding IR scores remain at 0.5364 and 0.5671, slightly above the attack threshold of 0.5, resulting in joint attack failure. Nevertheless, our method substantially reduces IR detection confidence compared with both the clean observations and competing methods. These examples indicate that residual IR detections can be a limiting factor for joint attack success, despite effective suppression in the visible modality.

\section{Discussion}
\label{sec:discussion}
This work represents an exploratory step toward surface-realizable cross-modal adversarial camouflage from an algorithmic perspective, investigating how three-dimensional vehicle geometry and shared material attributes jointly influence adversarial effectiveness in visible and infrared imaging. Unlike conventional adversarial patterns that can be implemented through printed stickers or decals, physically realizing our designs requires coordinated control over multiple material properties and imaging responses. This introduces interdisciplinary challenges involving materials science, optics, and thermal engineering, including spectral reflectance, thermal emissivity, surface microstructure, and heat transfer. Moreover, translating optimized material configurations into physical surfaces may require advanced fabrication techniques, precision equipment, and careful material characterization to ensure consistency between simulated and real-world responses. Therefore, rather than claiming immediate physical manufacturability, we position this work as an initial algorithmic exploration of a promising research direction. Future work will incorporate physically calibrated material models, fabrication-aware constraints, and real-world VIS--IR experiments to bridge the gap between algorithmic surface design and practical physical realization. This work is intended solely for academic research and is not intended for commercial use.

\end{document}